\documentclass[lettersize,journal]{IEEEtran}
\usepackage{amsmath,amsfonts}
\usepackage{array}
\usepackage[caption=false,font=normalsize,labelfont=sf,textfont=sf]{subfig}
\usepackage{textcomp}
\usepackage{stfloats}
\usepackage{url}
\usepackage{verbatim}
\usepackage{graphicx}
\usepackage{cite}
\usepackage{orcidlink}
\usepackage{hyperref}
\hypersetup{hidelinks}

\usepackage{amsmath}
\usepackage{ifthen}
\usepackage{color,colortbl}
\usepackage{tabularx}
\usepackage{booktabs}
\usepackage{siunitx}
\usepackage{graphicx}
\usepackage{multirow}   
\usepackage{array}      
\usepackage{adjustbox}

\usepackage{xcolor}

\newsavebox{\hlbox}
\newcommand{\hl}[1]{%
  \sbox{\hlbox}{\foreignlanguage{arabic}{#1}}%
  \leavevmode\hbox{\beginL\colorbox{yellow}{\usebox{\hlbox}}\endL}%
}

\usepackage[linesnumbered,ruled,vlined]{algorithm2e}
\SetKwInput{KwIn}{Input}
\SetKwInput{KwOut}{Output}

\usepackage{fontspec}
\usepackage[english,bidi=default]{babel}
\babelprovide[import]{arabic}

\babelfont[arabic]{rm}[
  Path = ./fonts/amiri/,
  BoldFont = Amiri-Bold.ttf,
  ItalicFont = Amiri-Italic.ttf,
  BoldItalicFont = Amiri-BoldItalic.ttf
]{Amiri-Regular.ttf}
\babelfont[arabic]{sf}[
  Path = ./fonts/amiri/,
  BoldFont = Amiri-Bold.ttf,
  ItalicFont = Amiri-Italic.ttf,
  BoldItalicFont = Amiri-BoldItalic.ttf
]{Amiri-Regular.ttf}

\providecommand{\textarabic}[1]{\foreignlanguage{arabic}{#1}}

\addto\captionsenglish{%
  \renewcommand{\figurename}{Fig.}%
  \renewcommand{\tablename}{TABLE}%
}
\newboolean{commentsOn}
\setboolean{commentsOn}{true}

\newcommand{\shortsectionBf}[1]{\vspace{4pt}\noindent{\bf #1}}

\usepackage{xspace}
\newcommand{\system}{{\textsc{\small{WalawAya}}}\xspace}

\usepackage{ifthen}

\ifthenelse{\boolean{commentsOn}}{
    \newcommand{\reham}[1]{{\color{red}{\bf RM:} #1}}
    \newcommand{\eyad}[1]{{\color{blue}{\bf ED:} #1}}
}{
    \newcommand{\reham}[1]{}
    \newcommand{\eyad}[1]{}
}

\usepackage{float}

\usepackage{lettrine}
\renewcommand{\IEEEPARstart}[2]{%
  \lettrine[lines=2, loversize=0, nindent=0em]{#1}{#2}%
}

\begin{document}

\title{WalawAya: A Resource-Constrained End-to-End ASR Framework for On-Device Detection of Quranic Recitation and Tajweed Errors}

\author{Eyad~Nasr\,{\orcidlink{0009-0003-9819-3815}},~Muhammad~Zaid~Dar\,{\orcidlink{0009-0003-2971-6360}},~Furqan~Sajjad\,{\orcidlink{0009-0009-9133-3655}},~and~Reham~Mohamed~Aburas\,{\orcidlink{0009-0002-1364-0229}}
\thanks{E. Nasr, M. Z. Dar, F. Sajjad, and R. M. Aburas are with the Department of Computer Science and Engineering, American University of Sharjah, Sharjah 26666, UAE (e-mail: b00095634@alumni.aus.edu; b00096168@alumni.aus.edu; b00094983@aus.edu; raburas@aus.edu).}%
\thanks{This work was supported by the Undergraduate Research Fund at the American University of Sharjah, UAE.}%
}%
\markboth{}%
{Nasr \MakeLowercase{\textit{et al.}}: WalawAya: On-Device Quranic Recitation and Tajweed Error Detection}




\maketitle

    \begin{abstract}
    Accurate recitation of the Quran in accordance with the rules of correct Quranic recitation (\textit{Tajweed}) is a fundamental practice for Muslims worldwide. 
    Yet, many learners lack access to qualified instructors, and existing digital tools often struggle to detect subtle pronunciation and \textit{Tajweed}-related errors.
    We present \system, a free offline mobile application for on-device recitation assessment that detects and reports recitation errors in near-real-time. \system uses a novel end-to-end speaker-independent framework comprising two models: (1) a base model for accurate transcription, trained on 477.68 hours of recitations, and (2) a \textit{Tajweed} model built on the base model to identify and annotate \textit{Tajweed} rules, trained on 24.4 hours of annotated recitations covering the final Quranic volume. Both models are fine-tuned from a pretrained Whisper-tiny checkpoint using recordings from 25 professional reciters.
    
    The base model achieves a CER of 0.294\%, a WER of 1.389\%, and a \textit{Tajweed} F1 score of 98.7\% on validation data. To evaluate \system in realistic settings, we conducted an IRB-approved user study with 21 participants from the general Muslim population. In real-world settings, the \textit{Tajweed} model achieves a CER of 3.35\% and a \textit{Tajweed} F1 score of 86.37\%, demonstrating robust performance under practical usage conditions.

    We deploy \system on Android using Flutter supporting continuous recitation and near-real-time feedback. The models require 75 MiB of storage and 273MB of RAM during inference, with a 1.03-second average response time in the best-performing configuration. \system eliminates server costs, preserves user privacy, and enables near-real-time recitation assessment through fully on-device processing.
    
    \end{abstract}


\section{Introduction}
\label{sec:introduction}

\IEEEPARstart{A}{ccurate} recitation of the Holy Quran is a deeply important religious and linguistic practice for Muslims worldwide. The Quran is recited from memory during the five daily obligatory prayers in Arabic,
and Muslims are recommended to recite it in accordance with \textit{Tajweed}, a precise set of phonetic and prosodic rules governing correct pronunciation, elongation, assimilation, and nasalization \cite{nelson_2001}.
Even minor inadvertent deviations can alter the intended meaning of a verse. Traditionally, learners practice under the supervision of a qualified \textit{qari} (recitation expert) who listens and provides correction. Despite its effectiveness, this model is geographically constrained and inaccessible to millions of Muslims worldwide, particularly in non-Arabic-speaking regions.

Automatic Speech Recognition (ASR) offers a promising path toward automated recitation feedback. Holy Quran Speech Recognition (HQSR) is a specialized subfield of Arabic ASR that targets the unique phonetic, prosodic, and linguistic characteristics of Quranic recitation. 
While general-purpose Arabic ASR systems have matured considerably~\cite{Dhouib_2022,Hussein_2022}, HQSR remains challenging due to the strict diacritization of Quranic Arabic~\cite{Aldarmaki_2023}, the canonical nature of the text, the subtlety of Tajweed rules, and the scarcity of annotated training data for incorrect recitation~\cite{Alfadhli_2023}.
%
Existing commercial tools, such as the Tarteel application \cite{Tarteel_2026}, and prior systems proposed in the literature \cite{Tantawi_2021, Thirafi_2018, ElAmrani_2017, Harere_2023} provide character-level HQSR; however, none support \textit{Tajweed} error detection.
%


This paper presents \system, an end-to-end (E2E) system for detecting and reporting Quranic recitation and \textit{Tajweed} errors. 
At a high level, the pipeline proceeds as follows. Audio recitations from 25 professional reciters are collected from the Quran-MD dataset~\cite{Salman_2026}, preprocessed, and paired with normalised Imlaei reference transcriptions produced via a custom script-normalisation algorithm. 
Two speaker-independent Whisper-based models are trained in sequence. First, a base model is fine-tuned from the \texttt{whisper-tiny-ar-quran} checkpoint~\cite{tarteel_checkpoint} using 477.68 hours of audio covering the full Quran. Then, a \textit{Tajweed} model is further fine-tuned from the resulting base model checkpoint using 24.4 audio hours of the final volume of the Quran (\textit{Juz}~30) paired with manually constructed \textit{Tajweed}-annotated Imlaei transcriptions. 

To evaluate the system under realistic conditions, we conduct an IRB-approved user study with 21 everyday Muslim participants, each producing both correct and incorrect (i.e., valid variants from other recitation styles) recitations spanning letter-level, diacritic-level, and \textit{Tajweed}-level mistake categories, yielding a novel test dataset of paired correct/incorrect recitations. Both fine-tuned models are quantised to GGML format and deployed on Android via a Flutter application that performs all audio preprocessing and ASR inference on-device using a native \texttt{whisper.cpp} integration, preserving user privacy and eliminating server costs while delivering near-real-time feedback. The system's key contributions are:


\begin{enumerate}
  \item A \textbf{\textit{Tajweed}-aware model} fine-tuned from our base Quranic ASR model with an extended vocabulary of \textit{Tajweed} tokens, trained on 24.4 hours of annotated recitation from the final volume of the Quran, achieving approximately 98.7\% Flexible \textit{Tajweed} F1 score on the validation set.
  The base model was fine-tuned from a pretrained Whisper-tiny checkpoint on 477.68 hours of recitation from 25 professional reciters, achieving a CER of 0.294\% and a WER of 1.389\% on the validation set.
  
  \item A \textbf{manually constructed Imlaei \textit{Tajweed} dataset} for \textit{Juz}~30, created by mapping Uthmani-script \textit{Tajweed} annotations to the Imlaei script compatible with the Whisper tokenizer.
  \item An \textbf{IRB-approved user study} with everyday Muslims producing both correct and intentionally incorrect recitations in the context of \textit{Hafs An Asim} style (i.e. recitations from different recitation styles), forming a novel test dataset for realistic model evaluation.
  \item A \textbf{free offline Flutter mobile application} for Android that runs all audio preprocessing and ASR inference locally via native \texttt{whisper.cpp} integration, supporting verse-by-verse and continuous recitation workflows with word-level error highlighting and \textit{Tajweed} feedback.
\end{enumerate}

\section{Related Work}
\label{sec:related_work}

\subsection{Arabic and Quranic Speech Recognition}
Arabic ASR is complicated by rich morphology, diglossia, and the routine
omission of short-vowel diacritics in text~\cite{Dhouib_2022}. Progress has
been driven largely by shared corpora and benchmark challenges spanning
broadcast and dialectal speech~\cite{Ali_2016_MGB2,ali2017speech,ali2019mgb},
on which end-to-end transformers now outperform modular HMM-DNN pipelines and
approach human transcribers~\cite{Hussein_2022}. Self- and weakly supervised
pre-training~\cite{Baevski_2020_wav2vec2,Radford_2023_Whisper} underpins most
recent Arabic systems, although coverage across Arabic varieties remains
uneven~\cite{Talafha_2023}. Beyond dialect coverage, pronunciation variation itself remains a source of recognition error; Alqudah et al.~\cite{alqudah2020arabic} address this for disordered Arabic speech with a rule-based phonetic dictionary generator that expands a standard MSA pronunciation lexicon roughly 25-fold to cover non-standard pronunciations. 
Another persistent challenge is diacritic recognition~\cite{Aldarmaki_2023,alsayadi2021arabic}, which is particularly critical in Quranic ASR, where even a single diacritic error can alter both  meaning and rule applicability.


Holy Quran Speech Recognition (HQSR) systems have accordingly been built as
narrow, closed-vocabulary recognizers: hybrid statistical or DNN-HMM acoustic
models trained on a handful of professional reciters and a small number of
chapters~\cite{Tantawi_2021,Thirafi_2018,ElAmrani_2017,al2017asr,rahman2021development}.
These approaches report low error rates, yet their test sets share speakers, chapters,
and recording conditions with training sets. 
End-to-end architectures remain relatively unexplored in Quranic ASR. For example, ~\cite{Harere_2023} proposed a CNN--BiGRU--CTC recognizer which achieves 8.34\% WER. Despite these advances, existing surveys identify \textit{Tajweed}-aware recognition as a largely unsolved challenge~\cite{Alfadhli_2023}.


\subsection{\textit{Tajweed} Rule Detection}


Research on \textit{Tajweed} recognition divides along the text--audio boundary. On the text
side, rule-based annotation systems extract \textit{Tajweed} patterns directly from
Quranic orthography with near-perfect precision~\cite{Alfaries_2015},
establishing that a reliable symbolic ground truth is achievable. 
In contrast, existing audio-based approaches are limited to classifying individual \textit{Tajweed} rules or a small closed set of rules from pre-segmented clips using MFCC features and shallow
classifiers~\cite{hassan2012pattern,Altalmas_2015,ahmad2018tajweed,alagrami2020smartajweed,al2018using,alsahafi2024empirical}.
Although these approaches report high accuracies, their formulation generally assumes the \textit{Tajweed} rule has
already been located and the utterance was already verified.  Neither family yields rule-level feedback over continuous
recitation.


\subsection{Mispronunciation Detection and Diagnosis}
Mispronunciation Detection and Diagnosis (MDD) systems share HQSR's need to compare an utterance against a canonical
reference, and contend with the same scarcity of annotated erroneous speech.
Recent approaches address this through pseudo-labeling, multi-view and
multi-task representation learning, and joint acoustic--linguistic feature
fusion over self-supervised
encoders~\cite{Yang_2022,Elkheir_2023,Zhu_2024,Zitkiewicz_2022,Alasadi_2020}.
The Iqra'Eval shared task~\cite{el2025iqra} transferred this paradigm to
Quranic recitation, with entrants fine-tuning Wav2Vec~2.0 variants under CTC
for phoneme-level insertion, deletion, and substitution
detection~\cite{mansour2025metapseud,abdelfattah2025automatic,daoud2025phoneme}.
Most entrants output phoneme-level error tags rather than named \textit{Tajweed} rules.
Abdelfattah et al.~\cite{abdelfattah2025automatic} are the exception: they
encode \textit{Tajweed} characteristics in a custom Quranic phonetic script and train a
multi-level CTC model.

Two gaps follow. First, existing \textit{Tajweed}-aware systems operate at the phoneme
level over a custom phonetic script; to our knowledge, none emits \textit{Tajweed} tags
inline within a standard Imlaei transcription, which allows rule violations to
be localized directly against an annotated reference text. Second, none
targets on-device inference. \system addresses both: it extends the
transcription vocabulary with explicit \textit{Tajweed} tokens, trains on 477.68 hours
of recitation, runs entirely on-device, and we evaluate it on paired
correct and incorrect recitations collected from everyday reciters.
%

\section{Background and Motivation}
\label{sec:background}

\subsection{The Quran and Oral Recitation}

The Holy Quran is the central religious scripture of Islam, believed by Muslims to be the divine words of Allah (God) revealed to the Prophet Muhammad~\textarabic{ﷺ} in Arabic. It consists of 30 volumes (\textit{Juz}), 114 chapters (\textit{Surah}), and 6,236 verses (\textit{Aya}). Unlike most written texts, the Quran has been preserved and transmitted primarily through oral recitation over 14 centuries. Muslims recite Quranic verses during their five daily obligatory prayers, and accurate memorization and recitation are considered acts of worship. The oral tradition is maintained through a chain of transmission (\textit{Isnad}) in which students recite under the direct supervision of a qualified teacher (\textit{Qari}), who corrects errors and certifies proficiency. 

\subsection{Tajweed: Rules of Recitation}

\textit{Tajweed} (lit.\ ``to make better or improve'') is the body of rules that governs correct pronunciation of Quranic Arabic \cite{Alfadhli_2023}. These rules specify how individual letters are articulated, how elongation (\textit{Mad}) is applied at specific positions, how nasalization (\textit{Ghunnah}) is produced, how assimilation (\textit{Idgham}) merges sounds across word boundaries, and how other phonetic rules interact \cite{al2018using, alagrami2020smartajweed}. 

There are ten canonical recitation styles (\textit{Qiraat}), each representing a legitimate oral transmission of the Quran. The most widely practiced style worldwide is \textit{Hafs An Asim}, which \system targets exclusively, consistent with prior HQSR systems restricted to the same recitation style~\cite{Tantawi_2021, Thirafi_2018}. All training data, reference texts, and correct test cases in this work use the \textit{Hafs An Asim} recitation style. Additionally, test cases that use recitation styles other than \textit{Hafs An Asim} are labeled as incorrect. Although these recitations are authentic and valid variants of the verses, they are considered incorrect within the scope of the \textit{Hafs An Asim} recitation.

\textit{Tajweed} rules vary in observability. Some rules (e.g., \textit{Mad} elongations, \textit{Ghunnah} nasalization, \textit{Idgham} assimilation, \textit{Ikhfa} softening, and \textit{Iqlab} substitution) can be encoded as explicit tokens in the transcription because they correspond to specific letter combinations with deterministic pronunciation consequences. Others, such as \textit{Tafkhim} (emphasis) and \textit{Waqf} (stopping), are expressed through subtle articulation or performance choices that are not easily tokenizable. The \system \textit{Tajweed} model focuses on rules that can be represented as explicit output tokens inserted at their corresponding positions in the Imlaei text. We summarize the used \textit{Tajweed} rules in Table~\ref{tab:tajweed-definitions}

\begin{table*}[t]
\scriptsize
\centering
\caption{The supported \textit{Tajweed} rules and their corresponding definitions. Rule names are adopted from Quran Foundation's API. The definitions are brief and do not capture the full scope of each rule.}
\label{tab:tajweed-definitions}
\renewcommand{\arraystretch}{1.3}
\begin{adjustbox}{width=\linewidth}
\begin{tabular}{>{\raggedright\arraybackslash}p{2.0cm}
                |>{\raggedright\arraybackslash}p{4.0cm}
                |>{\raggedright\arraybackslash}p{11.5cm}}

\toprule
\textbf{Category} & \textbf{Rule Tag} & \textbf{Definition} \\
\hline

\multirow{4}{=}{Madd (\textarabic{مد})}
  & Mad Tabeei (\textarabic{مد طبيعي}) & Natural elongation of 2 \textit{Harakat} \\ \cline{2-3} 
  & Mad Wajib (\textarabic{مد واجب}) & Elongation of 2, 4–5 \textit{Harakat} due to \textit{Hamzah} \\ \cline{2-3}
  & Mad Lazem (\textarabic{مد لازم}) & Obligatory elongation of 6 \textit{Harakat} due to \textit{Sukoon} \\ \cline{2-3}
  & Mad Jaiz (\textarabic{مد جائز}) & Permissible elongation of 2, 4, 6 \textit{Harakat} \\ \hline

\multirow{5}{=}{Idgham (\textarabic{إدغام})}
  & Idgham Ghunnah (\textarabic{إدغام بغنة}) & Merging with nasalization (\textit{Ghunnah}) \\ \cline{2-3}
  & Idgham NoGhunnah (\textarabic{إدغام بغير غنة}) & Full merging without nasalization \\ \cline{2-3}
  & Idgham Shafawi (\textarabic{إدغام شفوي}) & Vowelless \textit{Meem Sakinah} (\textarabic{مْ}) merging with Voweled \textit{Meem} (\textarabic{مَ, مِ, مُ}), with \textit{Ghunnah} \\ \cline{2-3}
  & Idgham Mutqaribain (\textarabic{إدغام متقاربين}) & Merging of two consecutive letters with similar points of articulation and characteristics  \\ \cline{2-3}  
  & Idgham Mutjanisain (\textarabic{إدغام متجانسين}) & Merging of two consecutive letters with similar points of articulation but different characteristics \\ \hline

\multirow{2}{=}{Ikhfa (\textarabic{إخفاء})}
  & Ikhfa (\textarabic{إخفاء}) & Partial nasal concealment \\ \cline{2-3}
  & Ikhfa Shafawi (\textarabic{إخفاء شفوي}) & Vowelless \textit{Meem Sakinah} (\textarabic{مْ}) hidden with the letter Baa (\textarabic{ب}), with \textit{Ghunnah} \\ \hline

\multirow{2}{=}{Other}
  & Iqlab (\textarabic{إقلاب}) & \textit{Noon Sakinah/Tanween} (\textarabic{نْ}, \textarabic{ً}, \textarabic{ٍ}, \textarabic{ٌ}) becomes \textit{Meem} (\textarabic{م}) with \textit{Ghunnah} \\ \cline{2-3}
  & Qalqala (\textarabic{قلقلة}) & Echoing bounce on stop consonants \\ 
\bottomrule
\end{tabular}
\end{adjustbox}
\end{table*}

\subsection{Challenges for Automatic Detection}

Many Quranic Arabic properties make HQSR challenging:


  \shortsectionBf{Strict diacritization.} Quranic Arabic is fully diacriticized (\textit{Tashkeel}), and the precise placement of diacritics (\textit{Harakat}) affects both meaning and \textit{Tajweed} rule applicability. General Arabic ASR systems typically ignore diacritics.
  
  \shortsectionBf{Closed vocabulary.} The Quran is a fixed canonical text. Any deviation from the reference text, including substitution of an individual letter or diacritic, constitutes a recitation error.
  
  \shortsectionBf{Multiple scripts.} The Uthmani script (used in printed Mus-hafs) contains specialized glyphs and markers that are not present in the Imlaei (standard Arabic orthography) script. Most Arabic ASR tokenizers are based on Imlaei, requiring a non-trivial mapping of \textit{Tajweed} annotations across scripts.
  
  \shortsectionBf{Scarcity of incorrect recitation data.} Training data consists almost exclusively of correct professional recitations. Models therefore have limited exposure to the error patterns they must detect in practice.

\subsection{Motivation for This Work}

The \textit{Qari}-student model is effective but may not be present worldwide. A \textit{Qari} must conduct individual listening sessions with each student, and access to qualified \textit{Qaris} is limited in non-Arabic-speaking regions and online learning contexts. \system is designed as a complementary tool that supports, rather than replaces, the traditional teacher-led learning model. This framing echoes recent findings that AI recitation tools function best as complementary aids rather than substitutes for spiritual and pedagogical guidance from a qualified teacher~\cite{birgun2026integrating}, and that their strongest documented contributions lie in automated evaluation and progress tracking alongside teacher's instruction~\cite{zainadun2025exploring}. 
The demand for such tools is reflected in commercial applications such as Tarteel~\cite{Tarteel_2026}, which has approximately 15 million users despite being limited to word-level error detection, with no \textit{Tajweed}-level detection.

Existing conceptual frameworks for recitation practice similarly emphasize the importance of real-time corrective feedback and progress tracking~\cite{ismail2024integrated}. \system addresses these needs through its verse-by-verse and continuous recitation modes, providing near-real-time \textit{Tajweed} feedback entirely on-device. 
This enables learners to practice independently or between instructor sessions, potentially reducing the workload of \textit{Qaris} and improving students’ preparedness.


\section{\system Datasets and Models}
\label{sec:system_design}

\begin{figure*}[t]
  \centering
  \includegraphics[width=\linewidth]{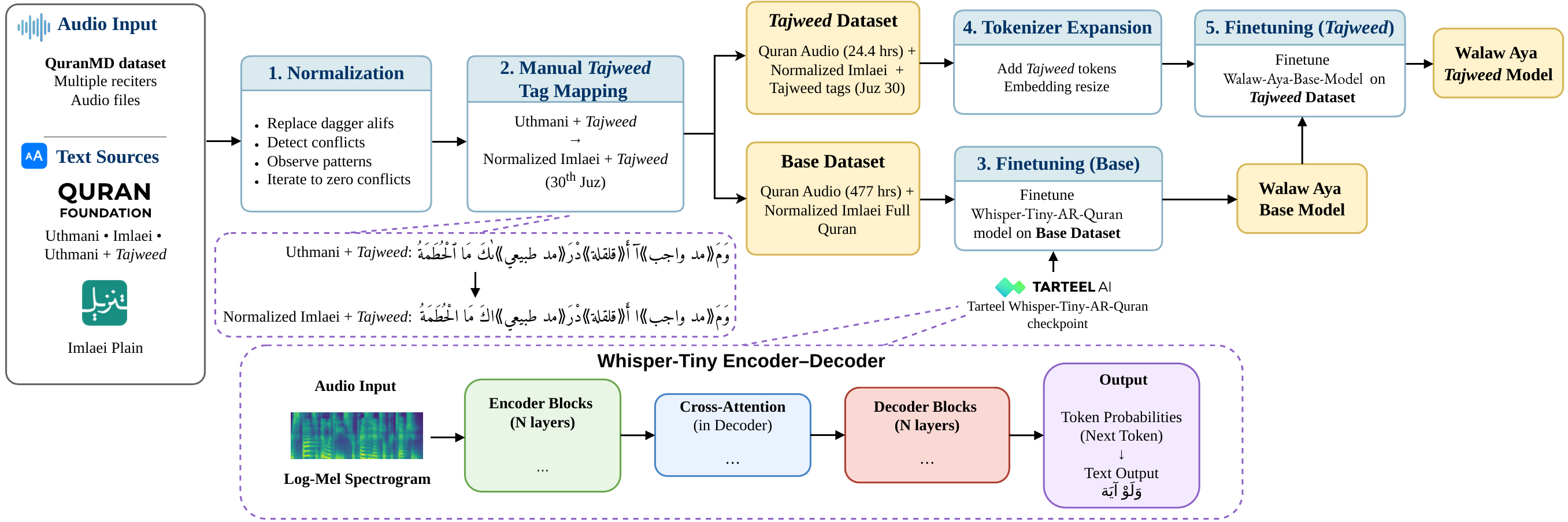}
  \caption{Dataset construction and model training pipeline for \system Base and \textit{Tajweed} models.}
  \label{fig:proposed-solution-block-diagram}
\end{figure*}

\system consists of two components: (1) a training pipeline that produces two fine-tuned ASR models, and (2) a Flutter-based Android mobile application that delivers on-device recitation feedback. Fig.~\ref{fig:proposed-solution-block-diagram} provides a high-level view of the training pipeline. Audio from multiple reciters is collected, preprocessed, and paired with Imlaei reference transcriptions (base model) or \textit{Tajweed}-annotated Imlaei transcriptions (\textit{Tajweed} model). The resulting models are quantized to GGML format and bundled in the mobile application.

\subsection{Text Preprocessing}

\shortsectionBf{Imlaei Script Normalization.}
We use two Quranic Imlaei text representations: (i) Imlaei text with all diacritics but with \textit{dagger alif}, and (ii) Imlaei plain text with missing diacritics but without \textit{dagger alif}. The Uthmani script, which contains \textit{Tajweed} symbols, uses a character set not fully supported by the Whisper tokenizer. Imlaei is compatible and is the format used by state-of-the-art systems such as Tarteel. However, the provided Imlaei text (i) contains \textit{dagger alif} (\textarabic{ـٰـ}) characters that must be removed while preserving important diacritics such as \textit{sukoon}, which are missing in the plain Imalei text (ii). Algorithm~\ref{alg:normalization} summarizes the normalization procedure that uses both Imlaei variants to produce our normalized Imlaei that is fully diacritized without the \textit{dagger alif}.

\begin{algorithm}[t]
  \caption{Imlaei Text Normalization and Validation}
  \label{alg:normalization}
  \KwIn{Imlaei text $T_i$, Imlaei plain text $T_p$}
  \KwOut{Normalized Imlaei text $T_i'$}
  Remove \textit{dagger alif} occurrences from $T_i$\;
  Apply rule-based corrections (manual and scripted replacements)\;
  Remove all diacritics from both $T_i$ and $T_p$\;
  \If{$T_i \neq T_p$}{
    Identify mismatched words\;
    Apply targeted fixes (replace/remove characters)\;
    Repeat validation\;
  }
  \Return $T_i'$\;
\end{algorithm}

\begin{table}[t]
  \centering
  \footnotesize
  \renewcommand{\arraystretch}{0.95}
\setlength{\extrarowheight}{0pt}
\setlength{\aboverulesep}{1pt}
\setlength{\belowrulesep}{1pt}
  \caption{Examples of Uthmani vs.\ Imlaei Script Differences}
  \label{tab:uthmani-to-imlaei}
  \begin{tabularx}{\linewidth}{X | X}
    \toprule
    \textbf{Uthmani} & \textbf{Imlaei} \\
    \midrule
    \textarabic{إِنَّ ٱلَّذِينَ كَفَرُوا۟ مِنْ أَهْلِ \hl{ٱلْكِتَـٰبِ}} &
    \textarabic{إِنَّ الَّذِينَ كَفَرُوا مِنْ أَهْلِ \hl{الْكِتَابِ}} \\ 
    \midrule
    \textarabic{أَلَمْ يَجِدْكَ يَتِيمًا \hl{فَـَٔاوَىٰ}} &
    \textarabic{أَلَمْ يَجِدْكَ يَتِيمًا \hl{فَآوَى}} \\
    \midrule
    \textarabic{\hl{وَإِنَّهُۥ} \hl{عَلَىٰ} \hl{ذَٰلِكَ} لَشَهِيدٌ} &
    \textarabic{\hl{وَإِنَّهُ} \hl{عَلَى} \hl{ذَلِكَ} لَشَهِيدٌ} \\
    \bottomrule
  \end{tabularx}
\end{table}

\shortsectionBf{Tajweed Annotation in Imlaei Script.}
A complete Uthmani-to-Imlaei \textit{Tajweed} alignment does not exist publicly. The Uthmani script introduces specialized glyphs absent from Imlaei, making automatic rule-transfer non-trivial. Table~\ref{tab:uthmani-to-imlaei} illustrates representative examples of these script differences.

We therefore manually converted the Uthmani \textit{Tajweed} annotations to their Imlaei equivalents for the final volume of the Quran (\textit{Juz}~30), carefully preserving tag positions relative to the normalized Imlaei text. Fig.~\ref{fig:proposed-solution-block-diagram} contains a representative sample of \textit{Tajweed}-annotated Imlaei text.



\subsection{Audio Dataset}

\shortsectionBf{Source Dataset.}
We use the Quran-MD dataset~\cite{Salman_2026}, which provides complete recitations from 30 reciters with verse-level segmentation of the entire Quran. After preprocessing, both the base and \textit{Tajweed} datasets contain 25 reciters.

\shortsectionBf{Audio Preprocessing}.
The applied preprocessing included:
\begin{enumerate}
  \item \textbf{Validation:} Corrupted or unreadable audio files were automatically skipped.
  \item \textbf{Reciter filtering:} Reciters using the different recitation styles (e.g. \textit{Warsh} style or \textit{Murattal} style) and teaching-format recordings (child repetition after a teacher) were excluded to maintain stylistic consistency. 
  \item \textbf{Duration filtering:} Samples longer than 30 seconds were removed to satisfy Whisper's practical input length constraint. This disproportionately excludes longer verses, which represent a known limitation.
\end{enumerate}

Two datasets resulted: a base dataset for all Quran chapters, and a \textit{Tajweed} dataset filtered to \textit{Juz}~30 samples. The datasets were split at the reciter level (80\% train, 20\% validation) to ensure evaluation is performed on unseen voices. Table~\ref{tab:dataset-split-stats} summarizes split statistics.




\begin{table}[!t]
  \centering
  \footnotesize
  \renewcommand{\arraystretch}{1.3}
  \caption{Base and \textit{Tajweed} Dataset Split Statistics}
  \label{tab:dataset-split-stats}
  \begin{tabularx}{\linewidth}{X c c c c}
    \toprule & 
    \multicolumn{2}{c}{Base} & \multicolumn{2}{c}{Tajweed} \\
    \cmidrule(lr){2-3}\cmidrule(lr){4-5}
    Split & Samples & Hrs & Samples & Hrs \\
    \midrule
    Train & 108,979 & 382.51 & 11,664 & 19.11 \\
    Valid & 26,285 & 95.17 & 2,912 & 5.29 \\
    \midrule
    \textbf{Total} & 135,264 & 477.68 & 14,576 & 24.40 \\
    \bottomrule
  \end{tabularx}
\end{table}

\subsection{\system HQSR Models and Training}

Both models are derived from \texttt{whisper-tiny-ar-} \texttt{quran}, Tarteel's fine-tuned version of OpenAI's Whisper-tiny \cite{tarteel_checkpoint}, which was already adapted to Quranic Arabic. Whisper is a transformer-based sequence-to-sequence ASR model that maps log-Mel spectrograms directly to text without separate acoustic or language models, making it a natural E2E HQSR baseline. During training, the models take audio recordings represented as log-Mel spectrograms as input, paired with their corresponding ground-truth text sequences as targets. During inference, only the audio is provided, and the model autoregressively generates the corresponding text sequence. Depending on the model, the output consists of either Imlaei transcription text or Imlaei text augmented with \textit{Tajweed} tags.

The \textbf{base model} is fine-tuned with the original tokenizer vocabulary and Imlaei reference text as targets. The \textbf{\textit{Tajweed} model} is subsequently fine-tuned from the base model checkpoint, extending the tokenizer vocabulary with custom \textit{Tajweed} tokens (e.g., \textarabic{قلقلة}, \textarabic{غنة}, \textarabic{مد طبيعي}) and using \textit{Tajweed}-annotated Imlaei text as targets. Extending the vocabulary allows the model to predict \textit{Tajweed} rule tokens as part of the transcription sequence, naturally aligned with the positions in the text at which rules apply.

\shortsectionBf{Data Augmentation.}
Audio augmentation was applied at the waveform level to improve robustness across pitch, speed, and noise conditions. SpecAugment was applied at the feature level. Table~\ref{tab:audio-augmentations} summarizes the augmentation configuration.

\begin{table}[t]
  \centering
  \footnotesize
  \renewcommand{\arraystretch}{1.3}
  \caption{Audio Augmentation Configuration}
  \label{tab:audio-augmentations}
  \begin{tabularx}{\linewidth}{X c c}
    \toprule
    \textbf{Augmentation} & \textbf{Parameters} & \textbf{Prob.} \\
    \midrule
    Additive Gaussian noise & Amplitude $[0.0005, 0.005]$ & 0.4 \\
    Gain adjustment & $[-6, +6]$\,dB & 0.3 \\
    Pitch shifting & $[-1.0, +1.0]$ semitones & 0.2 \\
    Time stretching & Speed factor $[0.95, 1.05]$ & 0.2 \\
    Clipping distortion & Percentile threshold $[5\%, 10\%]$ & 0.1 \\
    \midrule
    \multicolumn{3}{l}{\textit{SpecAugment}} \\
    Time masking & Max width 30 steps & --- \\
    Frequency masking & Max width 15 bins & --- \\
    \bottomrule
  \end{tabularx}
\end{table}

\shortsectionBf{Training Configuration.}
Both models were trained using Whisper's sequence-to-sequence setup with teacher forcing. Given an input audio sequence, the encoder extracts audio representations, which are subsequently processed by the decoder to generate the corresponding output token sequence. During training, Whisper utilizes teacher forcing to supply the decoder with ground-truth prior tokens at each step rather than relying on its own prior predictions. The models were optimized using the cross-entropy loss between the predicted token distributions and the ground-truth target tokens.
Table~\ref{tab:training-hyperparameters} lists the key training hyperparameters.


\begin{table}[t]
  \centering
  \footnotesize
  \setlength{\tabcolsep}{3pt}
  \renewcommand{\arraystretch}{1.0}
  \caption{Training Hyperparameters}
  \label{tab:training-hyperparameters}
  \begin{tabular}{@{}lp{0.60\linewidth}@{}}
    \toprule
    \textbf{Hyperparameter} & \textbf{Value} \\
    \midrule
    Train batch size & 32/device/step \\
    Eval batch size & 16/device/step \\
    Learning rate & $3 \times 10^{-5}$ \\
    Optimizer & AdamW ($\beta_1{=}0.9$, $\beta_2{=}0.999$, 
    $\epsilon{=}10^{-8}$) \\
    LR scheduler & Cosine (warmup ratio: 0.05) \\
    Training epochs & 10 \\
    Weight decay & 0.01 \\
    Mixed precision & bfloat16 \\
    \bottomrule
  \end{tabular}
\end{table}

\subsection{Mobile Application Architecture}

\begin{figure}[t]
  \centering
  \includegraphics[width=\linewidth]{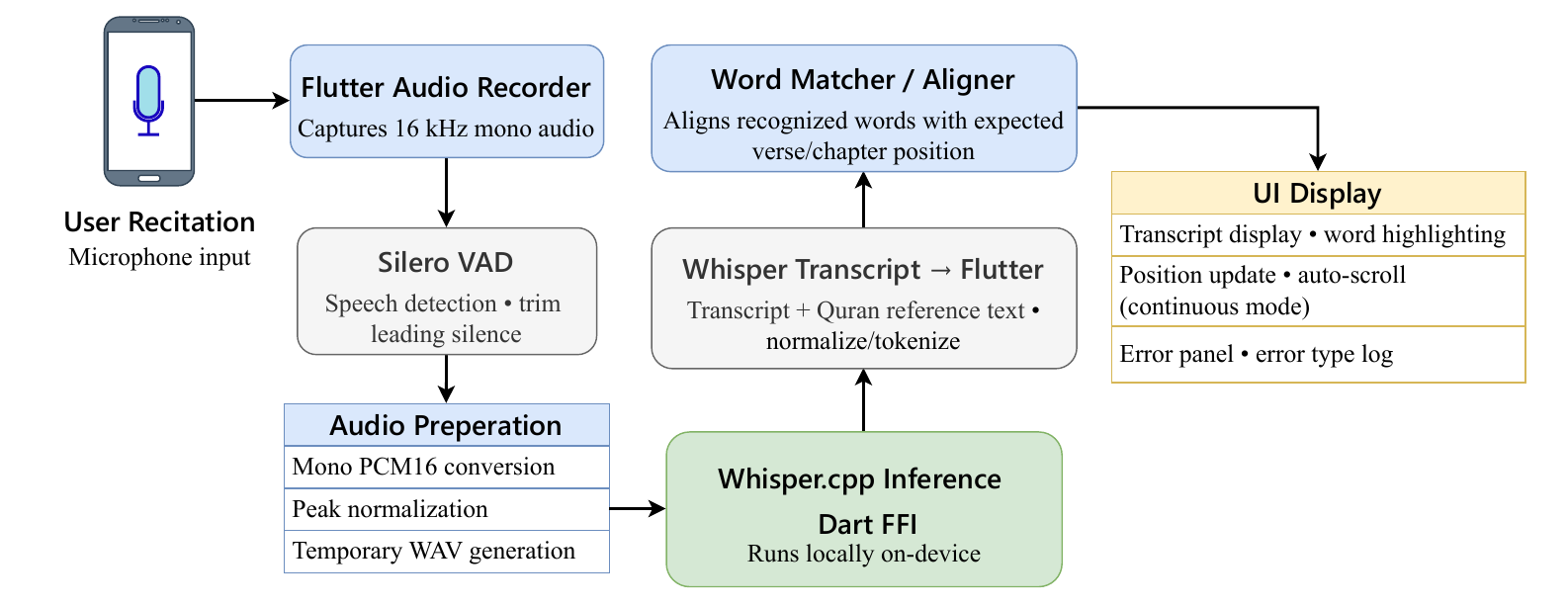}
  \caption{\system mobile application inference pipeline.}
  \label{fig:proposed-pipeline-block-diagram}
\end{figure}

The deployed application follows an on-device architecture in which recitation recording, preprocessing, speech recognition, alignment, highlighting, and error detection are performed locally on the Android device. Fig.~\ref{fig:proposed-pipeline-block-diagram} illustrates the mobile inference pipeline.

The application bundles two GGML-compatible whisper-tiny model variants: a standard Quran recitation model and a Tajweed-oriented model. It also bundles the Silero VAD ONNX model, Quran reference CSV assets, and \textit{Juz} 30 reference audio files. Each Whisper model variant requires approximately 75 MiB of storage and approximately 273 MB of RAM during inference. The base model contains 37.76 million parameters and requires 30.03 GFLOPs, while the \textit{Tajweed} model contains 37.19 million parameters and requires 29.96 GFLOPs. The GFLOP calculations were measured using a batch size of 1, a 30-second audio input represented by an $80\times3000$ mel-spectrogram, and a fixed decoder sequence length of 60 tokens in an uncached forward pass.
In verse-by-verse mode, the model is loaded for each transcription request, while in continuous mode, the active Whisper model is kept in a persistent native session for the duration of the recording session to reduce repeated model-loading overhead.

\subsection{Recitation Workflows}

\shortsectionBf{Verse-by-Verse Mode.}
The user selects a \textit{Surah} from a searchable list, views one \textit{Aya} at a time, records their recitation through the device microphone, and receives feedback after stopping the recording. The recorder captures 16 kHz mono WAV audio with platform-level automatic gain, echo cancellation, and noise suppression enabled where supported. The recorded file is then passed through Silero VAD, which rejects no-speech recordings and trims leading silence while intentionally preserving the end of the recording to avoid cutting valid recitation. The remaining audio is converted to mono PCM samples, peak-normalized, written back as a WAV file, and passed to the native Whisper inference engine.
For longer verse recordings, the preprocessed audio is split into 10-second chunks with a 1-second overlap. Each chunk is transcribed independently, and the resulting transcriptions are merged using word-overlap logic to prevent boundary words from being duplicated. If one chunk incorrectly predicts a boundary word but the other correctly recognizes it at its expected position in the verse, the correct prediction can be retained, preventing the word from being flagged as incorrect. However, if both chunks misrecognize the word or fail to detect it, the application flags it as incorrect or missing. 
The resulting transcription is compared against the selected \textit{Aya} reference text. The application highlights mismatched words in the verse and logs detailed error entries in the error panel. The raw and processed audio can also be played back for review. For \textit{Juz} 30 \textit{Surahs} with complete \textit{Tajweed} coverage, the recitation screen displays a \textit{Tajweed} toggle. When enabled, the application switches to the \textit{Tajweed} model and compares the output against the \textit{Tajweed}-annotated reference text.


\shortsectionBf{Continuous Mode.}
In continuous mode, the user selects a \textit{Surah} and recites continuously while the full \textit{Surah} is displayed in a scrollable view. The application captures a 16 kHz mono PCM16 audio stream and groups it into rolling audio windows. The current default configuration uses 5-second chunks with a 3-second overlap.
Each chunk is written to a temporary WAV file, passed through the same VAD and preprocessing pipeline, and transcribed using a persistent Whisper session that remains loaded during the continuous recording session.
After each chunk is transcribed, the application aligns the recognized words against a flattened word sequence of the selected \textit{Surah}. At the beginning of continuous recitation, the matcher can search across the full \textit{Surah} so that the app can lock onto the user even if they start from the middle. If multiple locations are too similar, the matcher waits for more evidence before selection. Once a reliable position is established, the matcher uses a narrower adaptive search window around the current position, with recovery behavior when multiple low-confidence chunks occur. The app highlights the current word, records matched and mismatched words, logs detected errors in the same error panel used by verse-by-verse mode, and automatically scrolls the \textit{Surah} view as the user progresses. Boundary words near the end of a chunk are handled conservatively so that a word is not marked wrong simply because it was split across two overlapping chunks.

\subsection{Text Normalization and Error Detection}
After inference, the application prepares both the recognized transcript and the reference text for comparison. The matcher uses a normalized Arabic representation for base-word alignment, standardizing common Arabic character variants and removing non-comparable symbols. At the same time, it preserves letter-level mark information from the original text so that diacritic-level errors can still be detected after the base words have been aligned.

In verse-by-verse mode, the matcher compares the recognized transcript against the selected verse and returns the word indices that should be highlighted. It detects missing words, extra words, wrong words, close letter-level substitutions, and diacritic-level mismatches. Diacritic mismatches are further classified where possible into \textit{Shaddah}, \textit{Sukun}, \textit{Tanween}, or general diacritic errors. The matcher intentionally ignores the final diacritic on the last letter of the final word of an \textit{Aya}, since this ending vowel can vary naturally depending on stopping behavior in recitation. For longer verse recordings that are processed in overlapping chunks, the matcher uses the chunk sequence to avoid duplicating clean words and to avoid prematurely marking boundary words as errors when the next chunk confirms them.

In \textit{Tajweed} mode, the matcher also evaluates \textit{Tajweed} tag positions in the recognized output and compares them against the \textit{Tajweed}-annotated reference text. Defined tag equivalence rules are applied for related \textit{Mad} categories, and missing predicted tags (i.e., no \textit{Tajweed} tag predicted at a position where one exists in the ground truth) are accepted for selected flexible \textit{Mad} tags such as \textit{Mad Jaiz}, \textit{Mad Tabeei}, and \textit{Mad Wajib}. Other missing or incorrect \textit{Tajweed} tags are logged as \textit{Tajweed} mismatches. Table~\ref{tab:tajweed-tag-equivalence} presents the equivalent tags associated with each reference \textit{Mad} tag.
%
%
In continuous mode, the same matching and error classification logic is applied to rolling chunk transcripts while maintaining a current position inside the flattened \textit{Surah} word sequence. This allows the app to estimate the current \textit{Aya} and word, update highlighting, auto-scroll, and accumulate errors across the recitation session.




\section{\system User Study}
\label{sec:dataset}

\subsection{User Study Design}
\label{sec:user_study_design}

\shortsectionBf{Motivation.}
No publicly available dataset contains paired correct and incorrect Quranic recitations from everyday Muslims suitable for evaluating \textit{Tajweed} error detection at this level of specificity. We therefore conducted an IRB-approved user study to construct such a dataset. 

\shortsectionBf{Dataset Construction.} The dataset was constructed around three categories of recitation errors: letters, diacritics, and \textit{Tajweed} rules. The Letters category covers verses containing errors involving either 1 or 3 letters, while the Diacritics category covers errors involving 1, 3, or 5 diacritics. The \textit{Tajweed} category covers violations of specific \textit{Tajweed} rules, with each subcategory corresponding to an individual rule.

For each subcategory, we prepared a correct and an incorrect version of the corresponding test case with the assistance of an expert \textit{Qari}, who helped identify and select suitable verses based on the specified error constraints. For the Letters and Diacritics categories, ``incorrect'' versions were constructed using correct authentic canonical variants from other Quranic recitation styles (e.g., \textit{Abu Ja'far} and \textit{Ibn Kathir}), providing legitimate contrasts with the \textit{Hafs An Asim} reference while preserving the sanctity and preservation of the Quranic text. For the \textit{Tajweed} category, incorrect versions were created by removing or replacing the corresponding \textit{Tajweed} tag.

\begin{figure}[t]
  \centering
  \includegraphics[width=\linewidth]{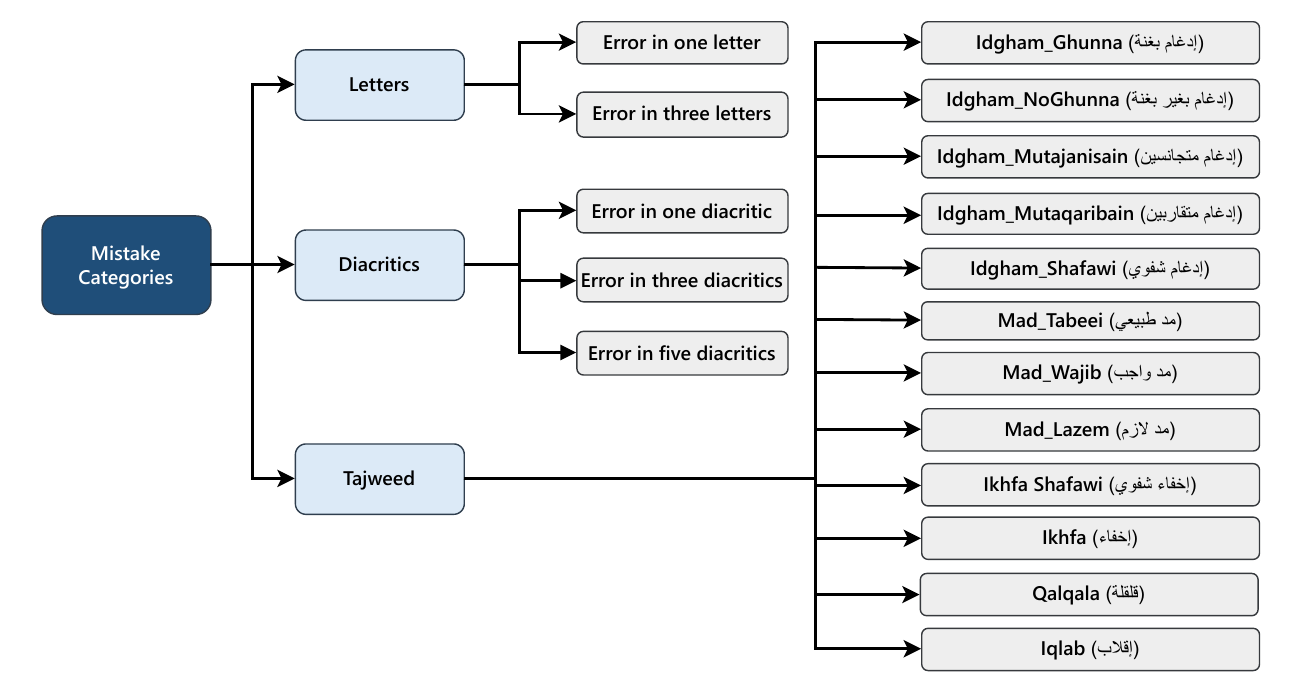}
  \caption{Test case categorization structure for the user study.}
  \label{fig:test-case-structure}
\end{figure}

\shortsectionBf{Test Case Allocation.} Each subcategory had three candidate verses, from which test cases were distributed across participants to ensure balanced verse coverage. Each participant completed 34 recordings: 17 correct and 17 incorrect recitations, covering all three error categories. Fig.~\ref{fig:test-case-structure} and Table~\ref{tab:test-case-structure} summarize the test case structure and allocation.

\begin{table}[t]
  \centering
  \footnotesize
  \renewcommand{\arraystretch}{1.3}
  \caption{Test Cases and Recordings Per Participant}
  \label{tab:test-case-structure}
  \begin{tabularx}{\linewidth}{l c X}
    \toprule
    \textbf{Category} & \textbf{Subcategories} & \textbf{Description} \\
    \midrule
    Letters & Error in 1, 3 & Mistakes in letters; count indicates errors per verse. \\
    Diacritics & Error in 1, 3, 5 & Mistakes in diacritics; count indicates errors per verse. \\
    \textit{Tajweed} & \textarabic{مد لازم}, \textarabic{مد طبيعي}, \dots & Each subcategory corresponds to a specific rule. \\
    \midrule
    Test cases/user & 17 & One verse per subcategory. \\
    Recordings/user & 34 & 17 correct + 17 incorrect recitations. \\
    \bottomrule
  \end{tabularx}
\end{table}

%
%

\shortsectionBf{Recruitment, Screening, and Study Procedure}
Participants were recruited and screened to establish their eligibility, including their ability to read the Quran and their self-reported \textit{Tajweed} proficiency. Eligible participants completed a consent form and demographic questionnaire, selected a session time (40--60 minutes), and were matched with same-gender facilitators in accordance with Islamic guidelines. The study was conducted entirely online, allowing participants to complete the sessions remotely while introducing realistic variability in microphone quality and recording environments. The study is approved by our university's IRB (protocol \#26-059). 

\shortsectionBf{Introduction, Task Execution, and Feedback.} Facilitators began by explaining the study purpose and research goals, then shared the user study website
and guided the participants through each test case. For each case, facilitators explained the correct and incorrect recitations before the participants recorded. The facilitating team included members with adequate \textit{Tajweed} knowledge, including a \textit{Hafith} (one who has memorized the entire Quran under the supervision of an expert). At the end of the study, participants were invited to suggest additional features or improvements to the application.

\section{Evaluation}
\label{sec:evaluation}

\subsection{Evaluation Metrics}

We evaluate model performance using four metrics: two standard metrics commonly used in ASR literature and two novel metrics specifically designed to assess the model's \textit{Tajweed} performance.

\begin{itemize}
  \item \textbf{Word Error Rate (WER):} The number of word-level insertions, deletions, and substitutions required to transform the predicted text into the reference, normalized by the reference word count.
  \item \textbf{Character Error Rate (CER):} The analogous metric computed at the character level. In Arabic text, diacritics are represented as individual Unicode combining characters attached to base letters. Consequently, CER accounts for errors in both letters and diacritics, making it more informative than WER for Quranic text, where diacritic-level accruacy is critical.
  \item \textbf{Exact \textit{Tajweed} F1 Score (ETFS):} Evaluates \textit{Tajweed} annotations by comparing predicted tag type and word-level position against the reference, requiring exact tag-type matches. Tags are extracted after stripping the text to Imlaei form, and word-level positions are computed on the clean text.
  \item \textbf{Flexible \textit{Tajweed} F1 Score (FTFS):} A variant of ETFS that counts a predicted tag as correct if it either exactly matches the reference tag or belongs to the same equivalence class. FTFS is our primary \textit{Tajweed} metric as it captures valid alternative elongation durations.
\end{itemize}

For the \textit{Tajweed} model, WER and CER are computed on clean text with all \textit{Tajweed} tokens removed, so that transcription accuracy and tagging accuracy are measured independently. Algorithm~\ref{alg:tajweed-f1} presents the ETFS and FTFS computation.

\begin{algorithm}[t]
  \footnotesize
  \caption{Exact and Flexible \textit{Tajweed} F1 Score}
  \label{alg:tajweed-f1}
  \KwIn{Reference text $R$, predicted text $P$, optional equivalence map $E$}
  \KwOut{ETFS, FTFS}
  Strip tags from $R$ and $P$ to obtain $R_c$, $P_c$\;
  Extract tag positions relative to $R_c$ and $P_c$\;
  $TP_E, FP_E, FN_E \gets 0$;\quad $TP_F, FP_F, FN_F \gets 0$\;
  \ForEach{$(pos_r, tag_r)$ in $R_{\text{tags}}$}{
    $equiv \gets E[tag_r]$ if $E$ defined, else $\{tag_r\}$\;
    \ForEach{$(pos_p, tag_p)$ in $P_{\text{tags}}$}{
      \If{$pos_r = pos_p$ \textbf{and} $tag_p = tag_r$}{$TP_E \mathrel{+}= 1$; mark matched; \textbf{break}}
      \If{$pos_r = pos_p$ \textbf{and} $tag_p \in equiv$}{$TP_F \mathrel{+}= 1$; mark matched; \textbf{break}}
    }
  }
  $FP_E \gets |P_{\text{tags}}| - TP_E$;\quad $FN_E \gets |R_{\text{tags}}| - TP_E$\;
  $FP_F \gets |P_{\text{tags}}| - TP_F$;\quad $FN_F \gets |R_{\text{tags}}| - TP_F$\;
  Compute precision, recall, F1 for Exact and Flexible cases\;
  \Return{ETFS, FTFS}\;
\end{algorithm}

\shortsectionBf{Tag Equivalence Classes.}
Some \textit{Mad} rules permit multiple valid durations, meaning that a single reference tag may correspond to several acceptable \textit{Tajweed} labels. To account for these alternatives during evaluation, we define equivalence classes that group tags representing valid alternative elongation durations. Elongation duration is measured in counts (\textit{Harakat}), where one count corresponds approximately to the time required to pronounce a single short vowel at a consistent recitation pace. For example, a duration of 2, 4, or 6 counts represents progressively longer elongations. Table~\ref{tab:tajweed-tag-equivalence} defines the equivalence classes used in our evaluation. For instance, \textit{Mad Jaiz} permits elongation of 2, 4, or 6 counts. Consequently, the predictions of \textit{Mad Tabeei} (2 counts), \textit{Mad Wajib} (4 counts), or \textit{Mad Lazem} (6 counts) are considered acceptable alternatives when the reference tag is \textit{Mad Jaiz}. This evaluation framework allows FTFS to account for valid recitation alternatives rather than penalizing predictions solely because their tags differ from the reference.



\begin{table}[t]
  \centering
  \scriptsize
  \renewcommand{\arraystretch}{1.5}
  \caption{\textit{Tajweed} Tag Equivalence Classes}
  \label{tab:tajweed-tag-equivalence}
  \begin{tabularx}{\linewidth}{l X}
    \toprule
    \textbf{Reference Tag} & \textbf{Equivalent Tags} \\
    \midrule

    \textbf{Mad Jaiz} &
    \textit{Mad Jaiz} \quad ({\scriptsize\textarabic{مد جائز}}) \\
    ({\scriptsize\textarabic{مد جائز}}) &
    \textit{Mad Tabeei} \quad ({\scriptsize\textarabic{مد طبيعي}}) \\
    &
    \textit{Mad Lazem} \quad ({\scriptsize\textarabic{مد لازم}}) \\
    &
    \textit{Mad Wajib} \quad ({\scriptsize\textarabic{مد واجب}}) \\

    \midrule

    \textbf{Mad Tabeei} &
    \textit{Mad Tabeei} \quad ({\scriptsize\textarabic{مد طبيعي}}) \\
    ({\scriptsize\textarabic{مد طبيعي}}) &
    \textit{Mad Jaiz} \quad ({\scriptsize\textarabic{مد جائز}}) \\
    &
    \textit{Mad Wajib} \quad ({\scriptsize\textarabic{مد واجب}}) \\

    \midrule

    \textbf{Mad Lazem} &
    \textit{Mad Lazem} \quad ({\scriptsize\textarabic{مد لازم}}) \\
    ({\scriptsize\textarabic{مد لازم}}) &
    \textit{Mad Jaiz} \quad ({\scriptsize\textarabic{مد جائز}}) \\

    \midrule

    \textbf{Mad Wajib} &
    \textit{Mad Wajib} \quad ({\scriptsize\textarabic{مد واجب}}) \\
    ({\scriptsize\textarabic{مد واجب}}) &
    \textit{Mad Jaiz} \quad ({\scriptsize\textarabic{مد جائز}}) \\
    &
    \textit{Mad Tabeei} \quad ({\scriptsize\textarabic{مد طبيعي}}) \\

    \bottomrule
  \end{tabularx}
\end{table}

\subsection{Validation Set Results}

\begin{figure}[t]
    \centering

    \subfloat[]{
        \includegraphics[width=0.45\linewidth]{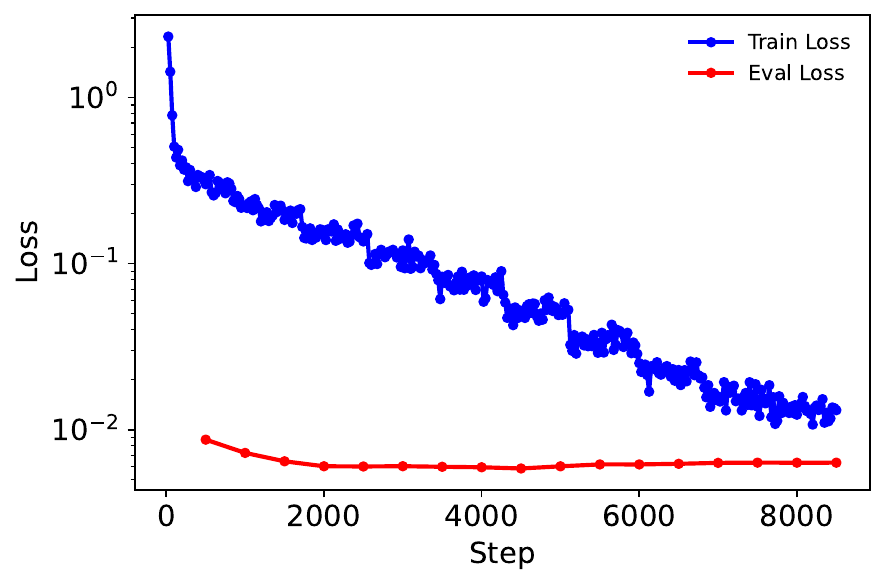}
    }
    \hfill
    \subfloat[]{
        \includegraphics[width=0.45\linewidth]{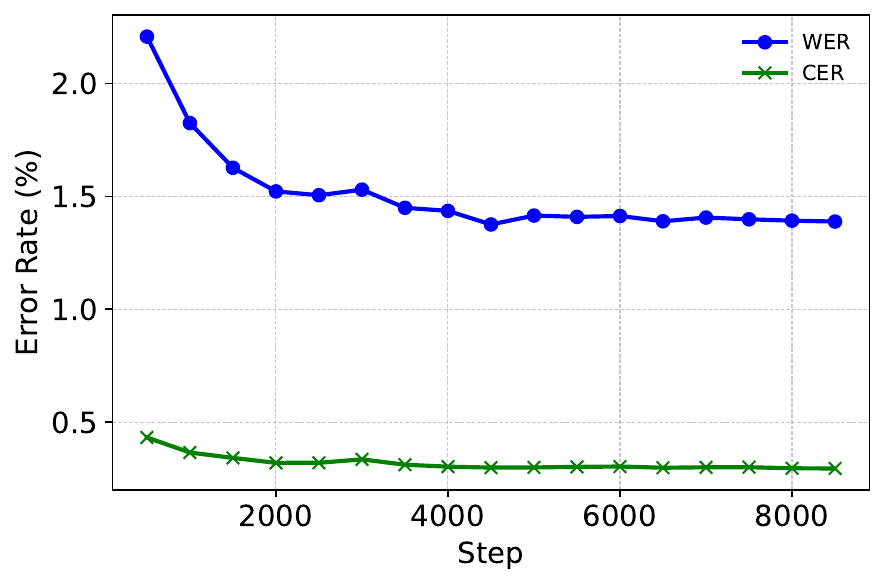}
    }

    \caption{Training and evaluation metrics for the base model over training steps. (a) Training vs.\ Evaluation Loss. (b) WER and CER over Time.}
    \label{fig:base-model-plot}
\end{figure}

\shortsectionBf{Base Model.}
%
CER decreases steadily from 0.432\% to 0.294\% and WER from 2.209\% to 1.389\%, with training loss converging consistently. Fig.~\ref{fig:base-model-plot} shows the learning curves.

\begin{figure*}[t]
    \centering

    \subfloat[.]{
        \includegraphics[width=0.31\linewidth]{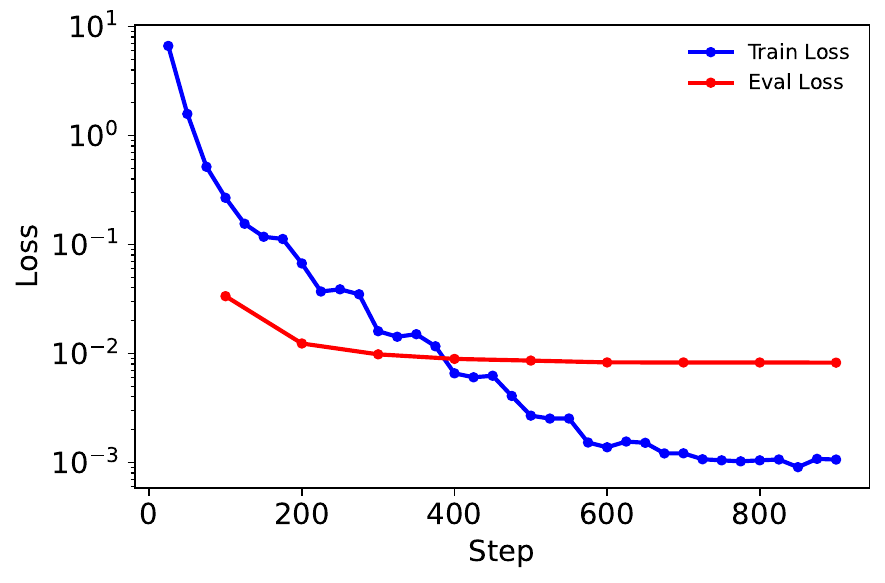}
    }
    \hfill
    \subfloat[]{
        \includegraphics[width=0.31\linewidth]{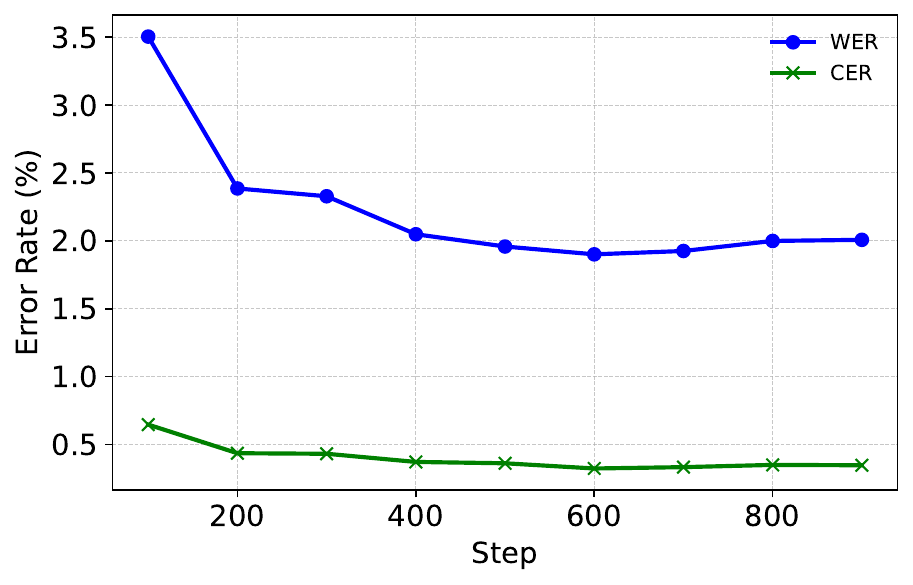}
    }
    \hfill
    \subfloat[]{
        \includegraphics[width=0.31\linewidth]{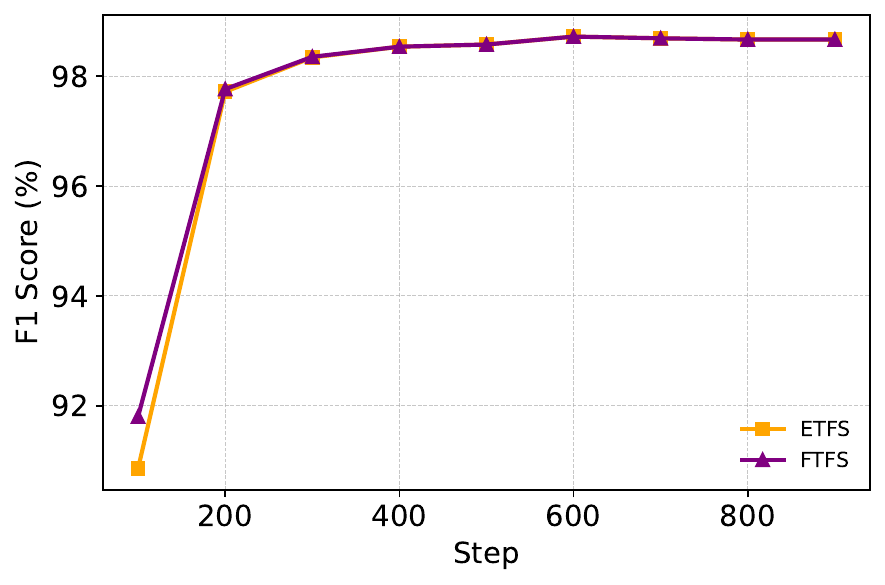}
    }

    \caption{Training and evaluation metrics for the \textit{Tajweed} model. (a) Training vs Evaluation Loss. (b) WER and CER over Time. (c) ETFS and FTFS over Time.}
    \label{fig:tajweed-model-plot}
\end{figure*}

\shortsectionBf{Tajweed Model.}
%
CER reaches 0.347\% and WER 2.007\% at convergence. Notably, ETFS and FTFS both reach approximately 98.7\%, demonstrating that the model accurately predicts \textit{Tajweed} tag type and position simultaneously. The negligible difference between ETFS and FTFS indicates that the model rarely confuses tags within defined equivalence classes. Fig.~\ref{fig:tajweed-model-plot} shows the learning curves.



\begin{figure}[t]
    \centering

    \subfloat[\label{fig:tajweed-tag-distribution}]{
        \includegraphics[width=0.75\linewidth]{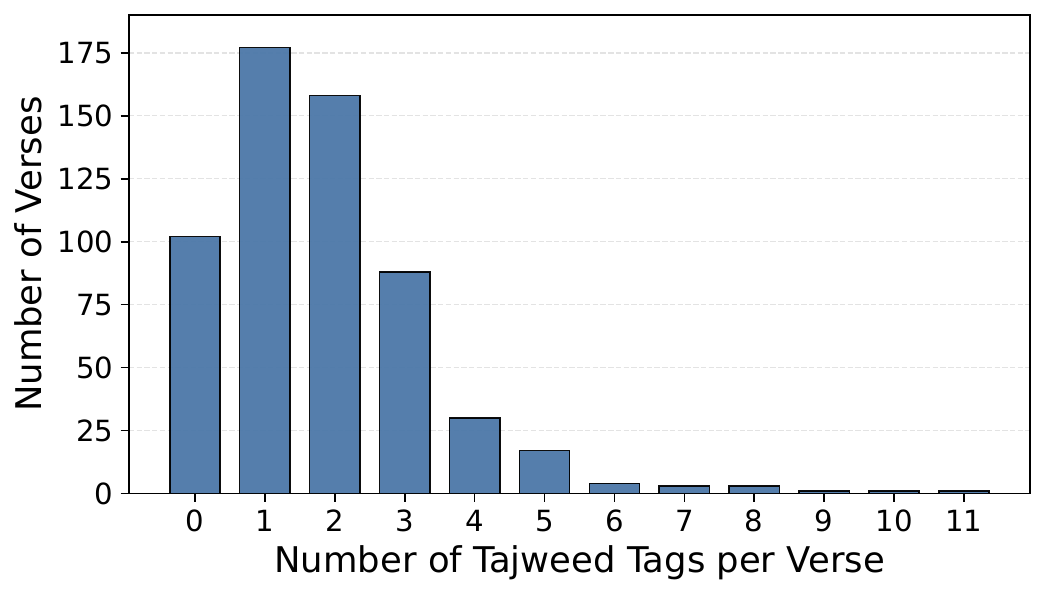}
    }
    \hfill
    \subfloat[\label{fig:tajweed_imbalance_analysis}]{
        \includegraphics[width=0.75\linewidth]{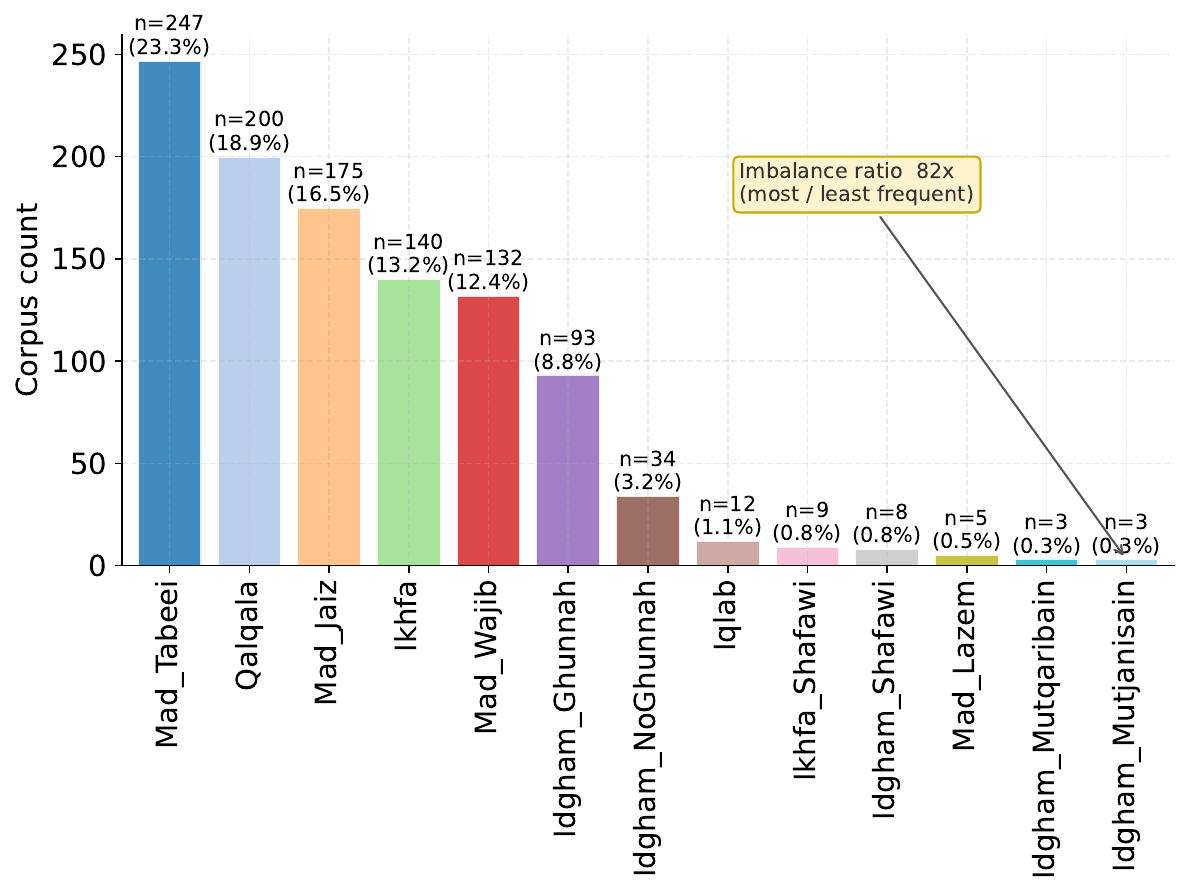}
    }

    \caption{\textit{Tajweed} tag distribution in the training dataset (\textit{Juz}~30). (a) \textit{Tajweed} tag count distribution. (b) \textit{Tajweed} tag distribution.}
    \label{fig:app-overview}
\end{figure}

The high validation F1 scores should be interpreted in the context of the tag distribution (Fig.~\ref{fig:tajweed-tag-distribution}). Most verses in \textit{Juz}~30 contain relatively few \textit{Tajweed} tags (0--2), as this volume of the Quran consists primarily of shorter verses. Consequently, simpler and more repetitive patterns dominate the evaluation set. The long tail of tag-dense verses introduces harder cases that are underrepresented.


\subsection{User Study Results}

\begin{figure}[t]
    \centering
    \includegraphics[width=0.75\linewidth]{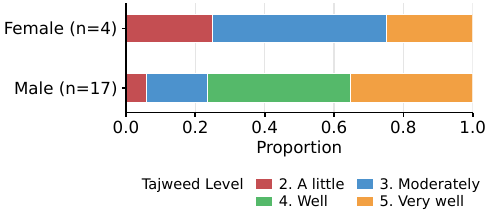}
    
    \caption{User study participant demographics and self-assessed \textit{Tajweed} proficiency.}
    \label{fig:user_study_participants_stats}
\end{figure}

\shortsectionBf{Participant Demographics.}
Fig.~\ref{fig:user_study_participants_stats} shows participant statistics. The study included participants who were predominantly male (81\%), with females comprising 19\%. Self-assessed \textit{Tajweed} proficiency skewed higher among male participants, while female participants mostly reported moderate or low proficiency.





\begin{figure*}[t]
    \centering

    \subfloat[]{
        \includegraphics[width=0.31\linewidth]{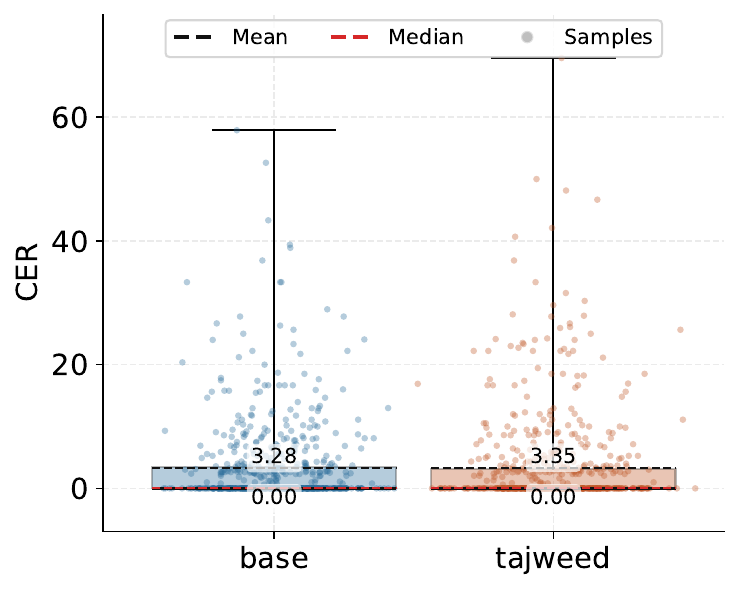}
    }
    \hfill
    \subfloat[]{
        \includegraphics[width=0.31\linewidth]{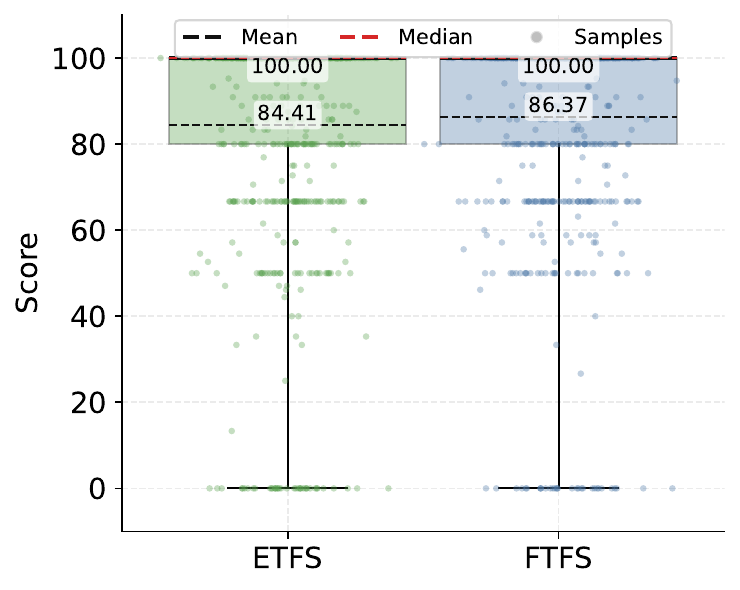}
    }
    \hfill
    \subfloat[]{
        \includegraphics[width=0.31\linewidth]{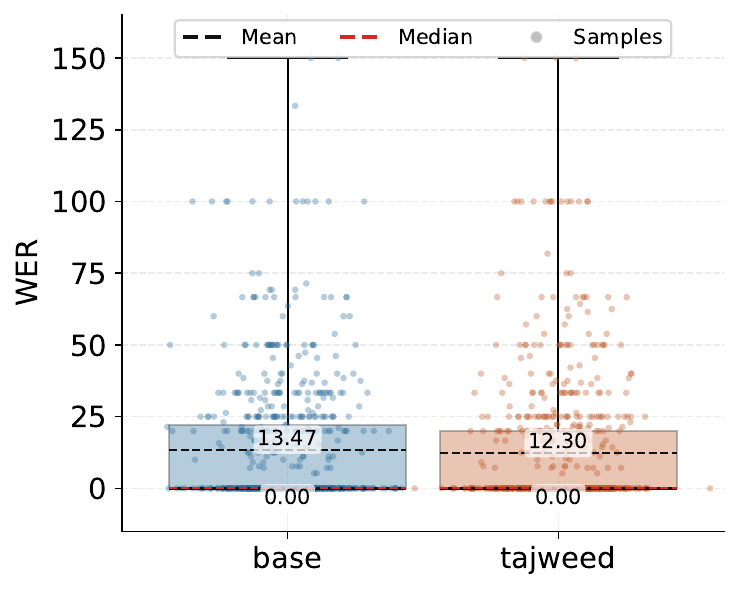}
    }

    \caption{Overall base and \textit{Tajweed} model performance on the user study dataset. (a) CER by Model. (b) ETFS and FTFS Distribution. (c) WER by Model.}
    \label{fig:models_overview_performance}
\end{figure*}

\shortsectionBf{Overall Model Performance.}
Fig.~\ref{fig:models_overview_performance} compares base and \textit{Tajweed} model performance across the full user study dataset. On average, the base model achieves 0.07\% lower CER, while the \textit{Tajweed} model achieves 1.17\% lower WER. The median CER for both models is 0\%, indicating that most recitations are transcribed without error, with the mean elevated by outliers. The average FTFS is 86.37\%, compared to 98.7\% on the professional-reciter validation set. The median FTFS is 100\%, again indicating that the mean is influenced by a subset of difficult cases. This realistic gap reflects the diversity of voices, pitches, speeds, and microphone conditions in the user study.


\begin{figure*}[t]
    \centering

    \subfloat[]{
        \includegraphics[width=0.31\linewidth]{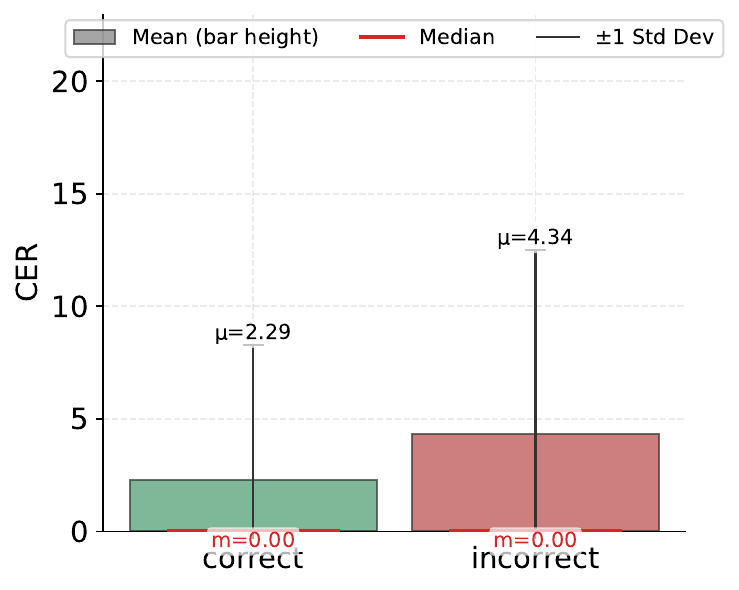}
    }
    \hfill
    \subfloat[]{
        \includegraphics[width=0.31\linewidth]{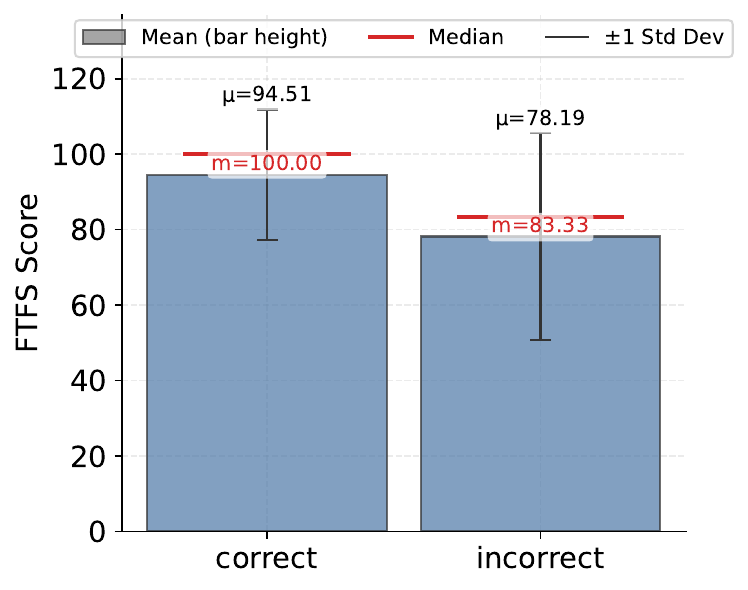}
    }
    \hfill
    \subfloat[]{
        \includegraphics[width=0.31\linewidth]{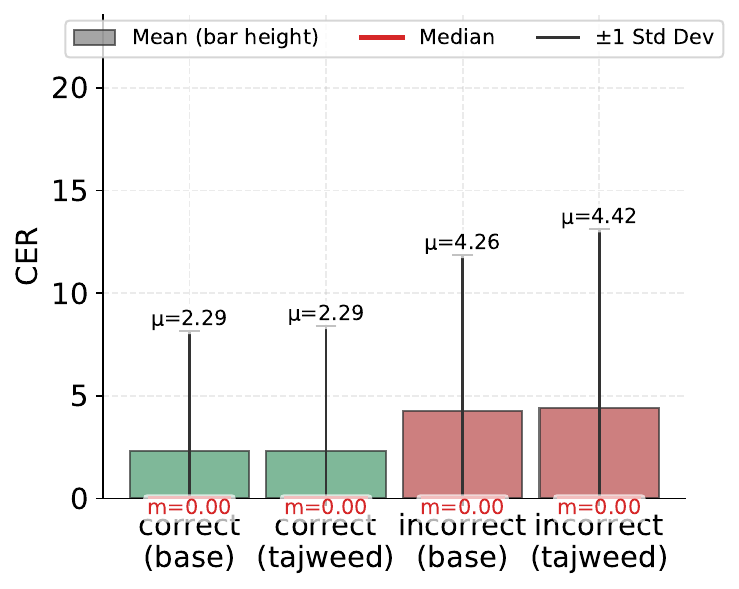}
    }

    \caption{Model performance by test case type (correct vs.\ incorrect recitation). (a) CER by Label. (b) FTFS by Label (\textit{Tajweed} Model). (c) CER by Label $\times$ Model.}
    \label{fig:correct_vs_incorrect_performance}
\end{figure*}

\shortsectionBf{Correct vs.\ Incorrect Recitations.}
%
Fig.~\ref{fig:correct_vs_incorrect_performance} reveals a substantial \textit{Tajweed} performance gap between correct and incorrect test cases. The median CER is 0\% for both correct and incorrect recitations, while the median FTFS is 100\% for correct recitations and 83.33\% for incorrect recitations.
This result is expected as the training data contains only correct recitations (\textit{Hafs An Asim}) from professional reciters and explains why the model performs better when user recitation is near-accurate. 

\begin{figure}[t]
    \centering

    \subfloat[]{
        \includegraphics[width=0.65\linewidth]{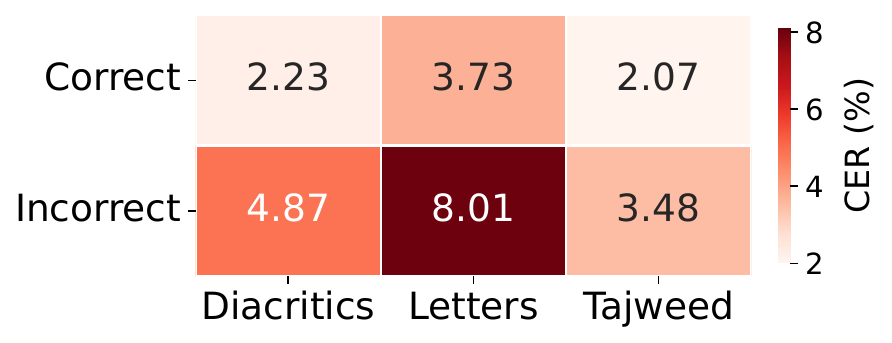}
    }
    \hfill
    \subfloat[]{
        \includegraphics[width=0.65\linewidth]{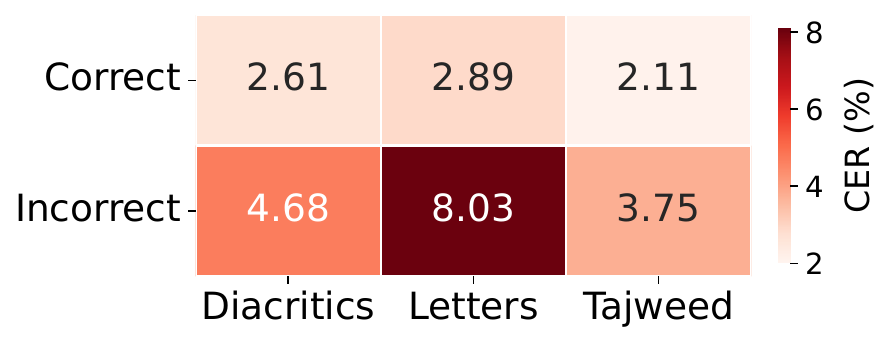}
    }

    \caption{CER interaction heatmap by test case type (correct/incorrect) and mistake category. (a) Base Model. (b) \textit{Tajweed} Model.}
    \label{fig:cer_interaction_heatmap}
\end{figure}

\shortsectionBf{Performance by Mistake Category.}
Fig.~\ref{fig:cer_interaction_heatmap} shows a CER interaction heatmap across test case type and mistake category. On average, recitations deviating from the correct recitation by a \textit{Tajweed} rule are captured more accurately (lower CER) than deviations in letters or diacritics. This statistic indicates that on average, the model performs better on text it has seen during training than on modified text it has not encountered. A notable anomaly appears in correct cases within the Letters category: the \textit{Tajweed} model outperforms the base model substantially. This may occur because the extended \textit{Tajweed} vocabulary helps the model account for how letters sound differently in the presence of \textit{Tajweed} rules, allowing it to place these tags rather than modifying letter predictions. 

\begin{figure*}[!t]
    \centering

    \subfloat[]{
        \includegraphics[width=0.31\linewidth]{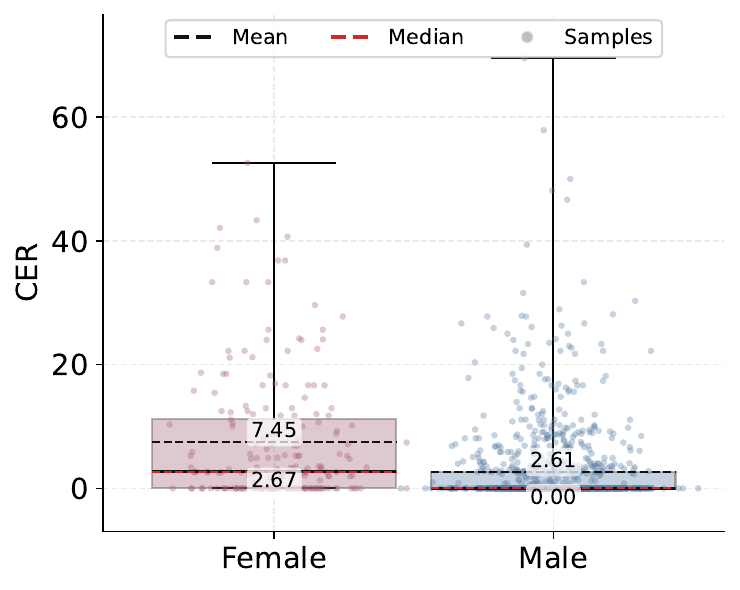}
    }
    \hfill
    \subfloat[]{
        \includegraphics[width=0.31\linewidth]{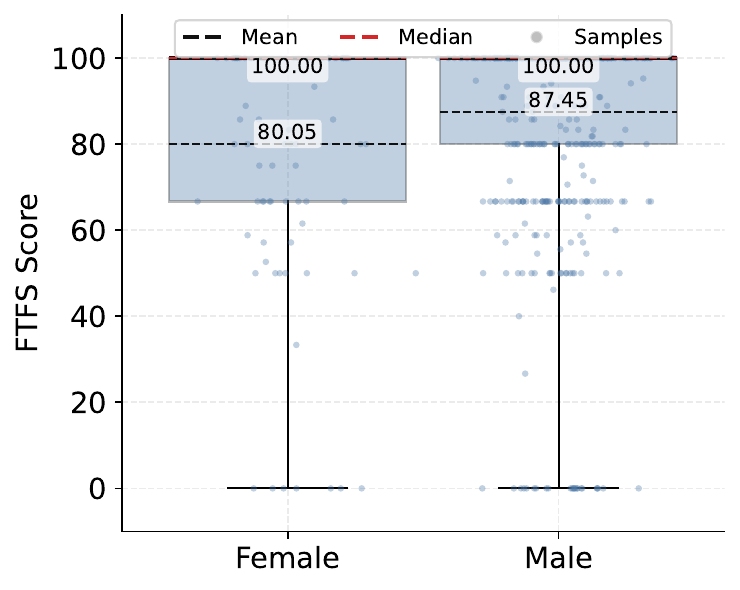}
    }
    \hfill
    \subfloat[]{
        \includegraphics[width=0.31\linewidth]{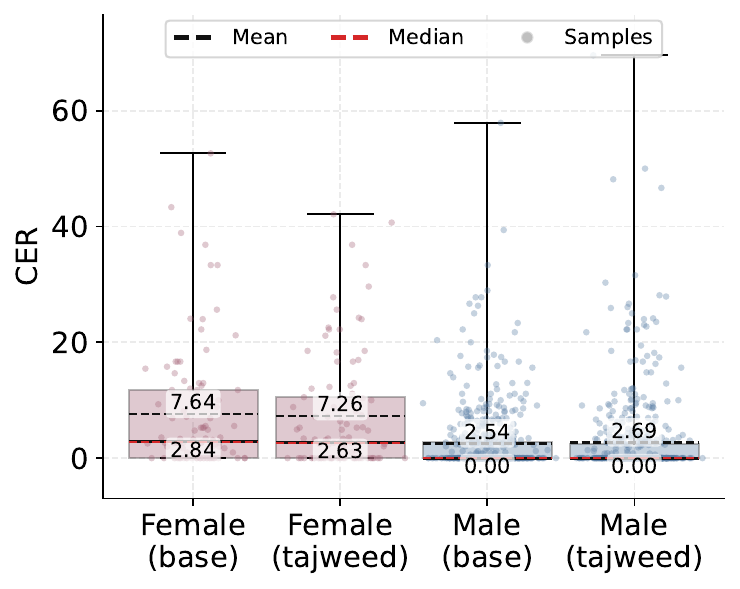}
    }

    \caption{Model performance stratified by participant gender. (a) CER by Gender. (b) FTFS by Gender (\textit{Tajweed} model). (c) CER by Gender $\times$ Model.}
    \label{fig:gender_performance}
\end{figure*}

\shortsectionBf{Gender Analysis.}
Fig.~\ref{fig:gender_performance} shows model performance by gender. On average, both models perform better with male reciters. However, this conclusion is weakened by the small number of female participants (4) and their lower self-assessed proficiency. When comparing medians (which are less sensitive to outliers), the gap narrows to 2.67\% CER, suggesting that pitch augmentation  might partially mitigate the male-domination in the training data.

\shortsectionBf{Tajweed Tag-Level Analysis.}
Fig.~\ref{fig:tajweed_imbalance_analysis} shows the distribution of \textit{Tajweed} tags in the last Quran volume. The distribution is heavily skewed toward \textit{Mad\,Tabeei}, with an imbalance ratio of approximately 82. Tags such as \textit{Iqlab}, \textit{Ikhfa\,Shafawi}, \textit{Idgham\,Shafawi}, and \textit{Mad\,Lazem} are rare in \textit{Juz}~30; tags such as \textit{Idgham\,Mutqaribain} and \textit{Idgham\,Mutjanisain} are among the rarest in the entire Quran.

\begin{figure*}[t]
    \centering

    \subfloat[
    ]{
        \includegraphics[width=0.45\linewidth]{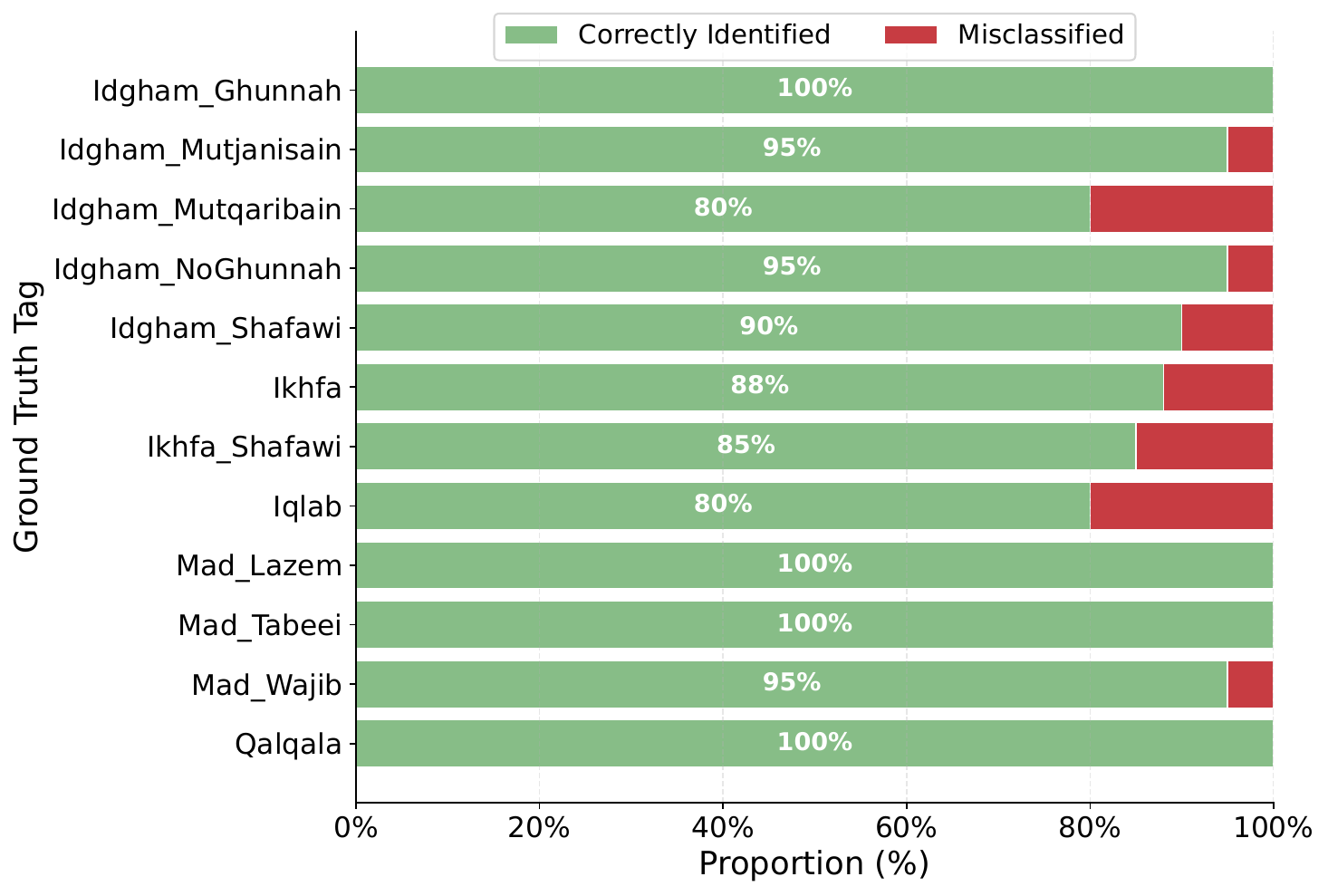}
        \label{fig:tajweed_confusion_standard}
    }
    \hfill
    \subfloat[
    ]{
        \includegraphics[width=0.45\linewidth]{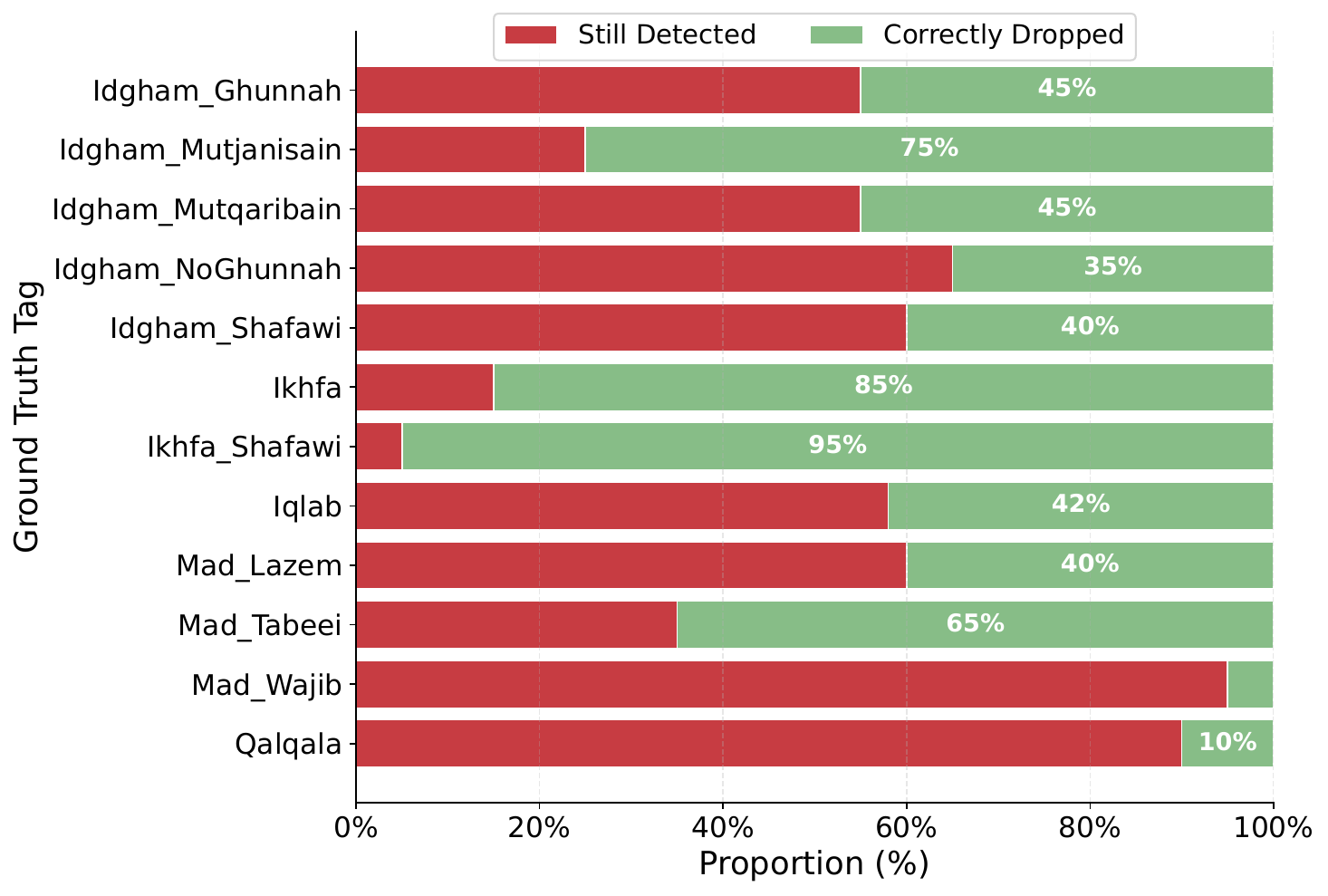}
        \label{fig:tajweed_confusion_cross}
    }

    \caption{Normalized stacked bar charts showing \textit{Tajweed} tag prediction performance by the \textit{Tajweed} model. (a) Standard evaluation on correct recitations, showing the proportion of correctly identified and misclassified tags. (b) Cross evaluation on intentionally incorrect recitations, showing the proportion of reference tags that were still detected despite being omitted in the recitation and those correctly dropped by the model.}
    \label{fig:tajweed_confusion_model_tajweed}
\end{figure*}

Fig.~\ref{fig:tajweed_confusion_model_tajweed} presents confusion bar charts for detecting \textit{Tajweed} tag prediction deviation. The standard confusion bar chart shows, for each \textit{Tajweed} tag, the proportion of cases where the model correctly identified the tag versus misclassified it. 
Overall, the model correctly identifies the majority of tags across categories. Notable exceptions are \textit{Idgham Mutqaribain} and \textit{Iqlab}, where roughly 20\% of cases were misclassified.

The cross confusion bar chart (Fig.~\ref{fig:tajweed_confusion_cross}) evaluate a different question: whether the model can detect \textit{Tajweed} deviations in incorrect recitations (i.e., test cases with mistakes) compared to their correct counterparts. Here, ``Correctly Dropped" means the model successfully detected the change by not predicting any tag or predicting a different tag rather than blindly reproducing the original tag.
``Still Detected" means the model failed to pick up on the deviation. The results show the model generally detects errors well, though \textit{Mad Wajib} and \textit{Qalqala} are clear weak points, where the model continues to predict the original tag even after it has been removed or replaced. 


\shortsectionBf{Baseline Comparison.}
Table~\ref{tab:user-study-summary} compares the proposed \system models against the Tarteel checkpoint baseline~\cite{tarteel_checkpoint}. The \system Base Model achieves the lowest CER of 3.28\%, improving upon the baseline CER of 4.26\%. The \system \textit{Tajweed} Model attains a comparable CER of 3.35\%, indicating that \textit{Tajweed}-specific adaptation introduces only a minimal impact on transcription accuracy.

In addition, \system \textit{Tajweed} Model achieves strong \textit{Tajweed} performance, with 84.4\% ETFS and 86.4\% FTFS. It is the only model in our comparison that is capable of producing \textit{Tajweed}-level output.

\begin{table}[t]
  \centering
  \scriptsize
  \setlength{\tabcolsep}{4pt}
  \renewcommand{\arraystretch}{1.2}
  \caption{\system Baseline Comparison} 
  \label{tab:user-study-summary}
  \begin{tabular}{l c c c}
    \toprule
    \textbf{Model} & \textbf{CER (\%)} & \textbf{ETFS (\%)} & \textbf{FTFS (\%)} \\
    \midrule
    Baseline (Tarteel Checkpoint) & 4.26 & --- & --- \\
    \system Base Model & \textbf{3.28} & --- & --- \\
    \system \textit{Tajweed} Model & 3.35 & \textbf{84.4} & \textbf{86.4} \\
    \bottomrule
  \end{tabular}
\end{table}

\subsection{Application Performance}

\begin{table*}[t]
\centering
\caption{Test devices, ordered from most to least recent}
\label{tab:devices_information}
\resizebox{\textwidth}{!}{%
\begin{tabular}{clllllcc}
\toprule
Device & Type & Released & Chipset & CPU & RAM & Inference time (s)~$\downarrow$ & RTF~$\downarrow$ \\
\midrule
Galaxy S25 Edge & Smartphone & May 2025 &
Snapdragon 8 Elite (3 nm) &
8-core, up to 4.47 GHz & 12 GB & 1.07 & 0.283 \\

Galaxy S25 Ultra & Smartphone & Feb 2025 &
Snapdragon 8 Elite (3 nm) &
8-core, up to 4.47 GHz & 12 GB & \textbf{1.03} & \textbf{0.275} \\

Galaxy S23 Ultra & Smartphone & Feb 2023 &
Snapdragon 8 Gen 2 (4 nm) &
8-core, up to 3.36 GHz & 8 GB & 1.83 & 0.487 \\

Galaxy A52s 5G & Smartphone & Sep 2021 &
Snapdragon 778G (6 nm) &
8-core, up to 2.4 GHz & 6 GB & 2.31 & 0.610 \\

Galaxy Tab S7 Lite & Tablet & Jun 2021 &
Snapdragon 750G (8 nm) &
8-core, up to 2.2 GHz & 4 GB & 2.99 & 0.792 \\

\bottomrule
\end{tabular}
}
\end{table*}

To evaluate the runtime performance of our inference pipeline, we benchmarked both the base and \textit{Tajweed} models on 10 verses sampled from \textit{Juz} 30, with 5 clips under 10 seconds in length and 5 clips between 10 and 30 seconds. We report results only for the under-10-second clips because audio files longer than 10 seconds are split into sub-10-second chunks before inference, following the chunking approach of \cite{whisper-quran-v1} to avoid drift on long verses. Consequently, sub-10-second segments are the actual unit of work the model processes regardless of the original verse's length. Each (model, verse) pair was run 3 times per thread configuration and the average was calculated, sweeping the thread count from 1 to 8 to identify the optimal setting for each device. This setup yields $2~\text{models} \times 5~\text{verses} \times 3~\text{repeats} \times 8~\text{thread counts} = 240$ inference runs per device on the under-10-second subset, repeated across 5 Android devices as listed in Table~\ref{tab:devices_information}. These devices span 4 device generations (2021--2025) and both smartphone and tablet form factors.

Table~\ref{tab:devices_information} summarizes each device's inference time and real-time factor (RTF), computed as follows: for each device we identify the thread count that minimizes the average inference time across both the base and \textit{Tajweed} models, then report the base/\textit{Tajweed} average inference time and RTF at that thread count. RTF is defined as inference time divided by audio duration, so values below 1 indicate faster-than-real-time processing. The Galaxy S25 Ultra achieves the lowest RTF (0.275) and the fastest average inference time (1.03s) among the tested devices. The two oldest devices, the A52s 5G and Tab S7 Lite, are noticeably slower, which is consistent with their older lower-tier chipsets.

\begin{table*}[t]
\tiny
\centering
\caption{Inference time and RTF by thread count, across devices (audio clips under 10s)}
\label{tab:devices_performance}
\resizebox{\textwidth}{!}{%
\begin{tabular}{c|cccc|cccc|cccc}
\toprule
 & \multicolumn{4}{c|}{S23 Ultra} & \multicolumn{4}{c|}{S25 Edge} & \multicolumn{4}{c}{S25 Ultra} \\
\cmidrule(lr){2-5}\cmidrule(lr){6-9}\cmidrule(lr){10-13}
 & \multicolumn{2}{c}{Inference time (s)} & \multicolumn{2}{c}{RTF}
 & \multicolumn{2}{c}{Inference time (s)} & \multicolumn{2}{c}{RTF}
 & \multicolumn{2}{c}{Inference time (s)} & \multicolumn{2}{c}{RTF} \\
\cmidrule(lr){2-3}\cmidrule(lr){4-5}\cmidrule(lr){6-7}
\cmidrule(lr){8-9}\cmidrule(lr){10-11}\cmidrule(lr){12-13}
Threads & Base & Tajweed & Base & Tajweed
& Base & Tajweed & Base & Tajweed
& Base & Tajweed & Base & Tajweed \\
\midrule
1 & 3.24 & 3.87 & 0.857 & 1.029
  & 1.91 & 2.17 & 0.480 & 0.578
  & 1.61 & 2.08 & 0.422 & 0.553 \\
2 & 2.94 & 3.06 & 0.781 & 0.810
  & 1.47 & 1.63 & 0.384 & 0.431
  & 1.33 & 1.63 & 0.351 & 0.432 \\
3 & 2.52 & 3.31 & 0.666 & 0.873
  & 1.39 & 1.40 & 0.367 & 0.372
  & 1.40 & 1.40 & 0.370 & 0.372 \\
4 & 2.32 & 1.99 & 0.631 & 0.527
  & 1.36 & 1.37 & 0.360 & 0.362
  & 1.34 & 1.38 & 0.355 & 0.366 \\
5 & \textbf{1.84} & \textbf{1.83} & \textbf{0.487} & \textbf{0.487}
  & 1.68 & 1.21 & 0.459 & 0.320
  & 1.23 & 1.22 & 0.326 & 0.322 \\
6 & 2.21 & 2.41 & 0.585 & 0.637
  & \textbf{1.06} & 1.07 & \textbf{0.282} & 0.284
  & 1.08 & 1.08 & 0.286 & 0.286 \\
7 & 2.12 & 2.32 & 0.559 & 0.613
  & 1.11 & 1.20 & 0.293 & 0.320
  & \textbf{1.04} & 1.05 & \textbf{0.277} & 0.277 \\
8 & 2.63 & 3.09 & 0.668 & 0.808
  & 1.31 & \textbf{0.93} & 0.347 & \textbf{0.247}
  & 1.16 & \textbf{0.91} & 0.310 & \textbf{0.241} \\
\bottomrule
\end{tabular}
}
\end{table*}

Table~\ref{tab:devices_performance} breaks this down further by thread count and model variant for the three most modern devices (S23 Ultra, S25 Edge, S25 Ultra), which we focus on here as they are the more performance-relevant configurations; the A52s 5G and Tab S7 Lite results follow the same general trend but at substantially higher latency, as summarized in Table~\ref{tab:devices_information}. Across all three devices, performance improves sharply from 1 to around 4--6 threads, after which returns diminish or, in some cases, reverse. Most devices reach their best inference time between 5 and 8 threads rather than at the maximum of 8, suggesting that thread contention or scheduling overhead offsets the benefit of additional parallelism beyond that point. 
This highlights the need for a calibration step in the application to determine the optimal thread configuration for each user's device.


\section{Discussion}
\label{sec:discussion}

\subsection{Key Findings}

The base and \textit{Tajweed} models both demonstrate strong performance on the professional-reciter validation set, with the \textit{Tajweed} model achieving near-perfect ETFS and FTFS (${\approx}$98.7\%) alongside competitive transcription accuracy. The key insight is that extending the Whisper vocabulary with explicit \textit{Tajweed} tokens and training on \textit{Tajweed}-annotated Imlaei text is sufficient to teach the model to accurately predict rule positions and types without any architectural modification. This insight confirms the feasibility of the E2E approach for \textit{Tajweed} annotation, building on the textual groundwork of~\cite{Alfaries_2015} and the acoustic characterization of~\cite{Altalmas_2015}.

On the user study dataset, the FTFS drops from 98.7\% to 86.37\%, reflecting the realistic diversity of everyday Muslim reciters. The performance gap between correct and incorrect recitations 
is expected given that training data consists entirely of correct professional recitations. This gap represents the primary limitation of the current approach.

The anomaly in the Letters category, where the \textit{Tajweed} model substantially outperforms the base model on correct recitations, is an interesting finding that warrants further investigation. Our hypothesis is that the extended vocabulary gives the \textit{Tajweed} model richer representations of how letters sound when \textit{Tajweed} rules are applied, allowing it to absorb sound changes into tokens rather than modifying letter predictions. Controlled ablation studies could confirm this.

A more detailed examination of \textit{Tajweed} tag predictions reveals that the model's ability to detect deviations varies across individual rules. In particular, \textit{Mad Wajib} and \textit{Qalqala} are the most challenging categories in incorrect recitations, as the model frequently continues to predict the original tag even when the corresponding rule has been removed/replaced. This pattern suggests that the model may rely heavily on learned associations between the expected textual context and its corresponding \textit{Tajweed} annotation, rather than being sufficiently sensitive to acoustic deviations in the recitation. This limitation is evident because the training data consists exclusively of correct recitations, providing no explicit examples of how these rules sound when incorrectly applied. As a result, the model learns to recognize the expected realization of these rules but may struggle to distinguish it from erroneous pronunciations. 

\subsection{Limitations}



\shortsectionBf{Whisper's audio duration and processing constraints.} Whisper's input length limit caused all samples longer than 30 seconds to be excluded, disproportionately removing longer verses from training and resulting in uneven verse representation across the Quran. Additionally, Whisper's architecture does not support fully streaming inference, requiring the continuous recitation mode to process audio through rolling chunks instead. This architectural constraint limits real-time responsiveness, as predictions are generated from successive audio segments rather than continuously as speech is received.

\shortsectionBf{Tajweed model scope and undetectable rules.} The \textit{Tajweed} model was trained on \textit{Juz}~30 due to the absence of a publicly available Uthmani-to-Imlaei \textit{Tajweed} alignment, requiring annotations to be prepared manually. Furthermore, the model is restricted to rules that can be represented as discrete output tokens. Rules such as \textit{Tafkhim} (emphasis) and \textit{Waqf} (stopping) involve subtle articulation or recitation choices that cannot be adequately captured through explicit output tags.

\shortsectionBf{Imbalanced user study.} The study included a limited number of participants with a gender imbalance (81\% male), preventing definitive conclusions about cross-gender generalization. We intend to expand the user study to achieve a more balanced participant distribution. The observed imbalance was partly due to a limited availability of female facilitators during the study period, which in turn constrained targeted outreach efforts to female participants relative to male participants.

\shortsectionBf{Model compression and inference optimization.} Since our models are small by design, no model compression techniques were applied in this work. 
%
Future work could investigate quantization 
and other optimization techniques to further reduce model size and inference latency. 
Given the importance of accuracy in Quranic 
recitation assessment, these optimizations must be carefully 
evaluated to minimize performance degradation while improving 
computational efficiency.



\section{Conclusion}
\label{sec:conclusion}

This paper presented \system, a free, offline mobile system for detecting Quranic recitation and \textit{Tajweed} errors. Two end-to-end deep learning models were developed: a base model achieving 0.294\% CER and 1.389\% WER, and a \textit{Tajweed} model achieving 0.347\% CER, 2.007\% WER, and approximately 98.7\% Flexible \textit{Tajweed} F1 Score on professional-reciter validation data. On an IRB-approved user study dataset of everyday Muslims, the \textit{Tajweed} model achieved an average CER of 3.35\% and average Flexible \textit{Tajweed} F1 Score of 86.37\%, reflecting realistic performance across diverse voices and recording conditions. 
The accompanying Flutter application performs all processing on-device using a native \texttt{whisper.cpp} integration, requiring no internet connection. The best-performing configuration requires 75MiB of storage and 273MB of RAM, with an average response time of 1.03 seconds.
Future work includes extending \textit{Tajweed} coverage,
applying model compression,
and integrating educational error explanations and pronunciation correction~\cite{bae2025unitcorrect}.



\bibliographystyle{IEEEtran}
\bibliography{references}

\end{document}